%% file: main.tex
\documentclass[11pt]{article}
\usepackage{genailab}
\usepackage{inconsolata}
\usepackage[english]{babel}
\usepackage{ragged2e,xurl,pdflscape,tikz,needspace,wrapfig}
\usepackage[section]{placeins}
\setcitestyle{numbers,square}
\usetikzlibrary{arrows.meta,shapes.geometric}
\renewcommand{\genailabaffiliation}{AutoResearch Arena: An Evidence-Linked Benchmark for Auto-research Agents}
\hypersetup{pdftitle={AutoResearch Arena: An Evidence-Linked Benchmark for Auto-research Agents},pdfauthor={}}
\renewcommand{\paperheader}[1]{%
  \thispagestyle{firstpage}%
  \noindent\begin{minipage}[c]{0.48\textwidth}\raggedright
    \includegraphics[viewport=633 732 1895 1051,clip,width=\linewidth,height=14mm,keepaspectratio]{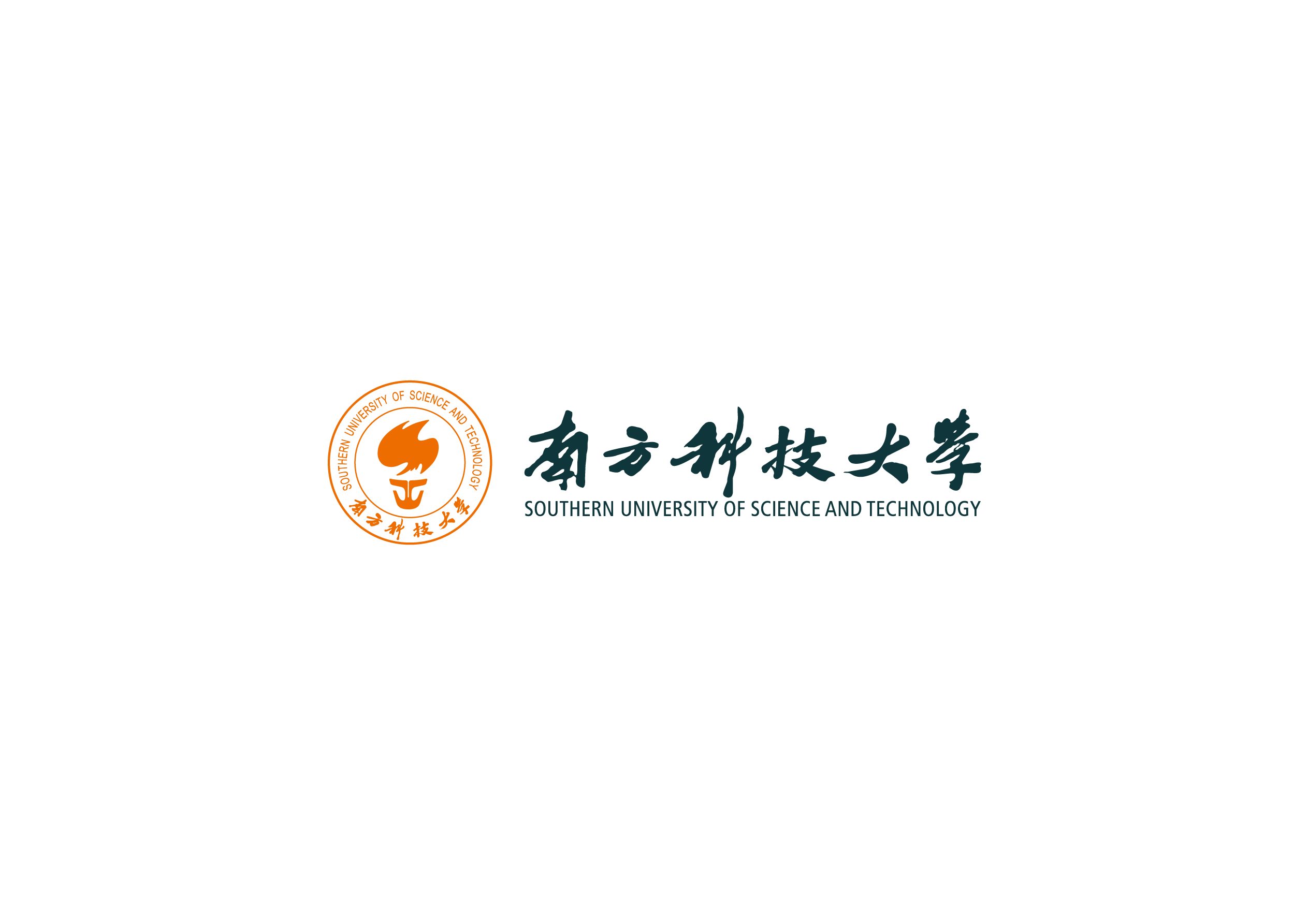}%
  \end{minipage}\hfill
  \begin{minipage}[c]{0.45\textwidth}\raggedleft
    \includegraphics[width=\linewidth,height=14mm,keepaspectratio]{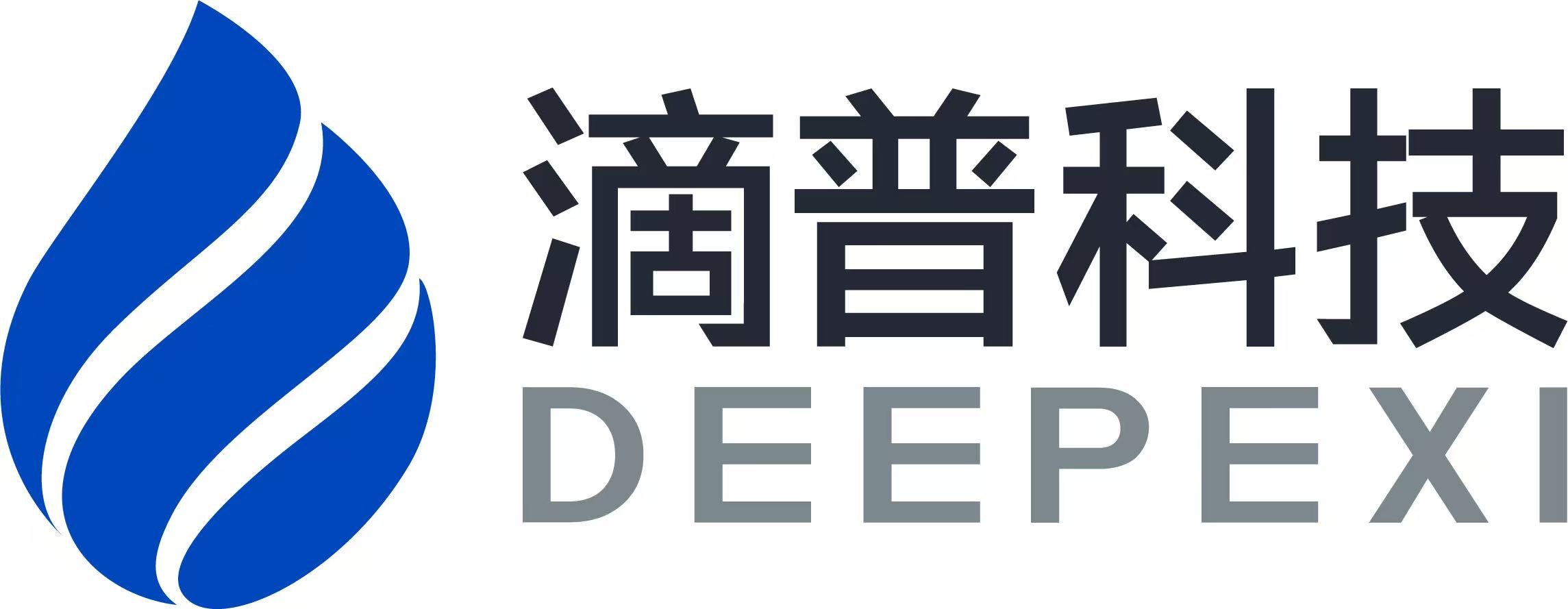}%
  \end{minipage}\par\vspace{8pt}%
  \noindent\textcolor{ruleGray}{\rule{\textwidth}{0.5pt}}\par\vspace{18pt}%
}
\begin{document}
\input{metadata}

\input{generated/english/body}
\end{document}

%% file: metadata.tex
\newcommand{\systemname}{\textsc{AutoResearch Arena: An Evidence-Linked Benchmark for Auto-research Agents}}
\paperheader{}
\papertitle{AutoResearch Arena: An Evidence-Linked Benchmark for Auto-research Agents}
\paperauthors{%
  \mbox{Jianbiao He}$^{1}$ \quad \mbox{Dawei Wang}$^{1}$ \quad \mbox{Ruofeng Yang}$^{2}$ \quad \mbox{Haoyuan Hu}$^{1}$ \quad \mbox{Mengru Wang}$^{3}$ \quad
  \mbox{Haifeng Bai}$^{4}$ \quad \mbox{Lei Yang}$^{4}$  \quad \mbox{Linyi Yang}$^{1,\dagger}$
}
\paperaffil{%
$^{1}$ Southern University of Science and Technology\\
$^{2}$ Shanghai Jiao Tong University\\
$^{3}$ Zhejiang University\\
$^{4}$ Deepexi Technology Co., Ltd.
}
\begin{paperabstract}
\small
\input{generated/english/abstract}

\end{paperabstract}
\daggernote

%% file: generated/english/abstract.tex
\textbf{AutoResearch Arena} benchmarks end-to-end computational research using shared task specifications and adapters that preserve each agent framework’s native workflow. Unlike evaluations that rely heavily on fixed baselines, our suite includes four from-scratch tasks and one with PPO starter code, preserving each framework's native workflow. The benchmark reports final-artifact scores, trajectories from logged measurements, and six-dimensional process assessments grounded in plans, experiment traces, reports, and execution logs. Across seven frameworks and four model configurations, 125 of 140 evaluation conditions yielded valid task scores. Where scores were comparable, the leading framework varied by task and model. An audit of one run uncovered an unsupported sensitivity claim and a change to the final estimator with no recorded retest. Separate measurement audits found that trajectory metrics were sensitive to logging choices and that agreement between two judges varied by process dimension. Code and benchmark results are available in the \href{https://github.com/agentos-openlab/researchclaweval-arena}{GitHub repository} and on the \href{https://betterrrrr.github.io/researchclaweval-arena/leaderboard/}{live leaderboard}.

%% file: generated/english/body.tex
\section{Introduction}\label{sec:1}

LLM-based research agents increasingly automate planning, experimentation, and reporting~\citep{ai_scientist_v2,ai_researcher}. Evaluating these systems requires assessing both their task performance and whether experimental evidence supports their conclusions and delivered artifacts. A competitive score can coexist with a misinterpreted observation, an unsupported claim, or a final implementation that was never retested. Outcome-only evaluation, therefore, provides an incomplete account of research quality, motivating evaluation of how research agents interpret observations and substantiate their claims~\cite{chen2026statefuldiscovery,lightman2024lets}.

Existing benchmarks provide interactive environments and execution traces~\cite{mlagentbench,mlgym}, artifact and replication checks~\cite{corebench,paperbench,scienceagentbench}, and broader scientific research suites~\cite{airs_bench,researchgym,astabench}. Evaluating heterogeneous research frameworks introduces a complementary challenge: many suites condition heavily on fixed starter repositories or force agents into a uniform benchmark-controlled loop, stripping away the native mechanisms -- such as agentic tree search, persistent cross-run memory, and reusable skills -- that distinguish modern frameworks. Comparable measurement across diverse systems requires retaining explicit execution, initialization, and validation conditions alongside the evidence needed to audit claims and trajectories~\cite{chen2026statefuldiscovery,prov_dm}. This motivates our central research question: \textbf{How can heterogeneous research agents be evaluated through shared, inspectable evidence while preserving their native workflows?}

To address this, we propose AutoResearch Arena, a unified benchmark and evidence-linked measurement interface for computational research agents. Centered on baseline-free, from-scratch research while explicitly recording starter-code conditions where present, the benchmark uses common task contracts and native-entry adapters to preserve each framework's workflow and execution boundaries. Framework-specific outputs map to 4 shared, source-referenced evidence roles: (1) plans, (2) experiment traces, (3) final reports, and (4) execution logs. On top of these records, the interface pairs task-specific outcome scores with numerical progress trajectories and six-dimensional process profiles. In particular, Evidence–Conclusion Closure (ECC)~\cite{chen2026statefuldiscovery} examines whether recorded observations support the scope and strength of reported claims, while State Consistency (SC)~\cite{prov_dm} verifies agreement across experiments, reports, and artifacts.

We apply AutoResearch Arena across 7 frameworks, 5 tasks, and 4 backbone model configurations, retaining 125 evaluable outcomes from 140 evaluation conditions. Our empirical study shows that no single framework dominates across task–model conditions, and that neither competitive endpoint scores nor longer wall-clock runtimes guarantee rigorous experimental closure. Evidence-linked case analysis -- including an ARIS~\cite{aris} closure audit -- exposes concrete breakdowns in observation interpretation, claim support, and final code that task scores alone conceal. Dedicated measurement audits further define the interpretive boundaries of these metrics: repeating measurements alters Update Rate in 32 of 61 eligible multi-point trajectories, and a matched-input dual-judge study over 722 dimension-level rating pairs quantifies cross-model scoring consistency under identical evidence. 
%Finally, cross-judge agreement varies across process dimensions, with quadratic weighted Cohen’s $\kappa$ ranging from 0.355 to 0.694, underscoring the need to report scoring uncertainty.

Our contributions are threefold:
\begin{enumerate}[leftmargin=1.6em,itemsep=3pt]
\item \textbf{Workflow-Preserving Benchmark Interface.} 
We introduce a standardized evaluation interface focused on baseline-free, from-scratch tasks with explicitly recorded starter-code conditions, using common task contracts, native-entry adapters, and 4 source-referenced evidence roles to evaluate 7 widely used autoresearch frameworks without distorting their native workflows.

\item \textbf{Evidence-Linked Outcome and Process Evaluation.} We pair task-specific outcomes with numerical progress trajectories and six-dimensional process profiles, making planning discipline, execution robustness, claim support (ECC), and final-artifact consistency (SC) directly inspectable beyond outcome scores.

\item \textbf{Empirical Evaluation and Measurement Audits.} We evaluate 7 frameworks, 5 tasks, and 4 model configurations, retaining 125 evaluable outcomes from 140 evaluation conditions. Based on that, we combine source-level case analyses with recording-sensitivity tests (61 multi-point trajectories) and a matched-input dual-judge audit (722 rating pairs with 95\% bootstrap intervals), clarifying both the behavioral trade-offs of current agents and the methodological limits.
\end{enumerate}

\section{Related Work}\label{sec:2}

\textbf{From AutoML to Autonomous Research Agents.} Early efforts to standardize automated machine learning and neural architecture search (NAS) established the importance of shared evaluation protocols, resource budgets, and transparent failure reporting. NAS~\citep{ying2019nasbench101,dong2020nasbench201}  guidelines address reproducibility and reporting \citep{lindauer2020best}, while AMLB compares AutoML frameworks under shared protocols with explicit failure reporting \citep{gijsbers2024amlb}. These efforts focus on evaluation within predefined search spaces. Automated discovery also spans heuristic law-finding and robot scientists \citep{langley1987scientific,king2004functional,king2009automation,schmidt2009distilling}, algorithm search in AutoML-Zero \citep{real2020automlzero}, and LLM-guided program search in FunSearch \citep{romera2024mathematical}. Recent research agents extend automation across literature synthesis, implementation, experimentation, and reporting through diverse architectures: agentic tree search in AI-Scientist-v2~\citep{ai_scientist_v2}, multi-role coordination~\citep{ai_researcher,evoscientist}; skill reuse and wiki-based review in ARIS \citep{aris}; staged idea-to-paper pipelines in AutoResearchClaw \citep{autoresearchclaw}; cumulative hypothesis memory in CycleResearcher~\citep{weng2025cycleresearcher} and DeepScientist \citep{deepscientist}, human-steerable workspaces in DrClaw \citep{drclaw}, and heterogeneous agentic coevolution \citep{ye2026heterogeneous}. Building on standardized evaluation in AutoML and NAS, AutoResearch Arena evaluates heterogeneous LLM research workflows from the process-level evidence perspective.

\noindent\textbf{Benchmarks for Scientific Research Agents.} To evaluate these LLM-based systems, a growing suite of benchmarks tests agents on machine learning and scientific tasks (Table~\ref{tab:related_benchmarks}). In practice, existing AutoResearch benchmarks follow three main paradigms. First, baseline-conditioned engineering benchmarks such as MLAgentBench~\citep{mlagentbench}, MLGym~\citep{mlgym}, MLE-bench~\citep{mlebench}, and RE-Bench~\citep{rebench} supply starter repositories or baseline code inside a controlled sandbox and score agents on incremental metric gains under fixed resource budgets. Second, replication and standalone-coding benchmarks such as CORE-Bench~\citep{corebench}, PaperBench~\citep{paperbench}, and ScienceAgentBench ~\citep{scienceagentbench} evaluate whether agents can reproduce published experimental results or generate self-contained scientific scripts from instructions and datasets. Third, broader research suites such as AIRS-Bench~\citep{airs_bench}, ResearchGym~\citep{researchgym}, and AstaBench~\citep{astabench} expand task coverage across scientific workflows and incorporate execution traces or rubric-based checks. Long-Horizon-Terminal-Bench (LHTB)~\citep{li2026lhtb} extends terminal evaluation to long-horizon containerized workflows, using deterministic subtask graders to award partial credit from final-state evidence \citep{chen2026statefuldiscovery}. AutoResearch Arena complements these benchmarks by combining support for native research workflows with source-linked outcome and process assessment, while explicitly auditing sensitivity.

\begin{table}[t]\centering
\fontsize{9}{10.8}\selectfont\setlength{\tabcolsep}{1.6mm}\renewcommand{\arraystretch}{1.10}
\caption{Representative benchmark evaluation compared with the AutoResearch Arena measurement interface.}\label{tab:1}\label{tab:related_benchmarks}
\begin{tabular}{@{}>{\RaggedRight\arraybackslash}p{\dimexpr 0.17000\linewidth-1.63200mm\relax}>{\RaggedRight\arraybackslash}p{\dimexpr 0.27000\linewidth-2.59200mm\relax}>{\RaggedRight\arraybackslash}p{\dimexpr 0.28000\linewidth-2.68800mm\relax}>{\RaggedRight\arraybackslash}p{\dimexpr 0.28000\linewidth-2.68800mm\relax}@{}}
\toprule
\textbf{Benchmark} & \textbf{Task initialization regime} & \textbf{Integration and deliverables} & \textbf{Process evidence} \\\midrule
MLAgentBench \citep{mlagentbench} & Baseline code for most tasks; some from-scratch tasks & Task descriptions, initial files, and task evaluators in a general code-execution environment & Interaction traces, workspace snapshots, intermediate performance, and process errors \\
MLGym / MLGym-Bench \citep{mlgym} & Baseline-conditioned benchmark; configurable task initialization & External agents, task-defined artifacts, and flexible evaluation interfaces & Action-observation feedback and cross-task performance profiles \\
ScienceAgentBench \citep{scienceagentbench} & From-scratch standalone program generation & Instructions, data, and optional expert knowledge; self-contained Python output & Program/output checks and five-stage scientific rubrics \\
PaperBench \citep{paperbench} & From-scratch paper replication & Paper and clarifications; a new repository with \texttt{reproduce.sh} & Code, execution logs, and outputs graded against hierarchical requirements \\
Long-Horizon-Terminal-Bench (LHTB) \citep{li2026lhtb} & Long-horizon containerized terminal tasks with intermediate subtasks & Terminal-Bench-style task with a natural-language goal, Docker image, configuration, and oracle or simulator & Deterministic subtask grading from final container-state evidence; dense partial reward \\
AutoResearch Arena (Ours) & Predominantly baseline-free (4 from-scratch tasks; 1 task with documented PPO starter code) & Common task contracts and native-entry adapters preserving native workflows; task-specific artifacts & 4 source-linked roles (plan, trace, report, logs), numerical trajectories, 6D process profiles, and reliability audits \\
\bottomrule
\end{tabular}

\end{table}
\FloatBarrier

\noindent\textbf{Evidence-Linked Evaluation of Native Research Workflows.} AutoResearch Arena differs from existing AutoResearch benchmarks along three core dimensions. First, rather than focusing on baseline modification or paper replication, our task suite targets end-to-end computational research workflows, emphasizing baseline-free, from-scratch implementation across four tasks. Second, instead of forcing heterogeneous systems into a uniform benchmark-controlled loop that strips away native mechanisms such as tree search, persistent memory, or reusable skills, AutoResearch Arena preserves each framework's native workflow through common task contracts, native-entry adapters, and explicit result-availability accounting. Third, we complement task-level scoring, including LHTB's dense subtask rewards \citep{li2026lhtb}, with evidence-linked process evaluation: native plans, traces, reports, and logs map to shared, source-linked evidence roles \citep{prov_dm}. Building on process supervision and rubric-guided LLM evaluation \citep{lightman2024lets,liu2023geval,mtbench}, we integrate task outcomes, numerical progress trajectories, and 6-dimensional process diagnostics -- audited via recording-sensitivity tests and cross-judge agreement \citep{cohen1968weighted} -- within a shared interface that makes the links between conclusions and final artifacts directly examinable across 7 widely used frameworks.

\section{Benchmarking Research-agent Workflows}\label{sec:4}
\label{sec:benchmark}

\begin{figure}[t]\centering
\includegraphics[width=\textwidth]{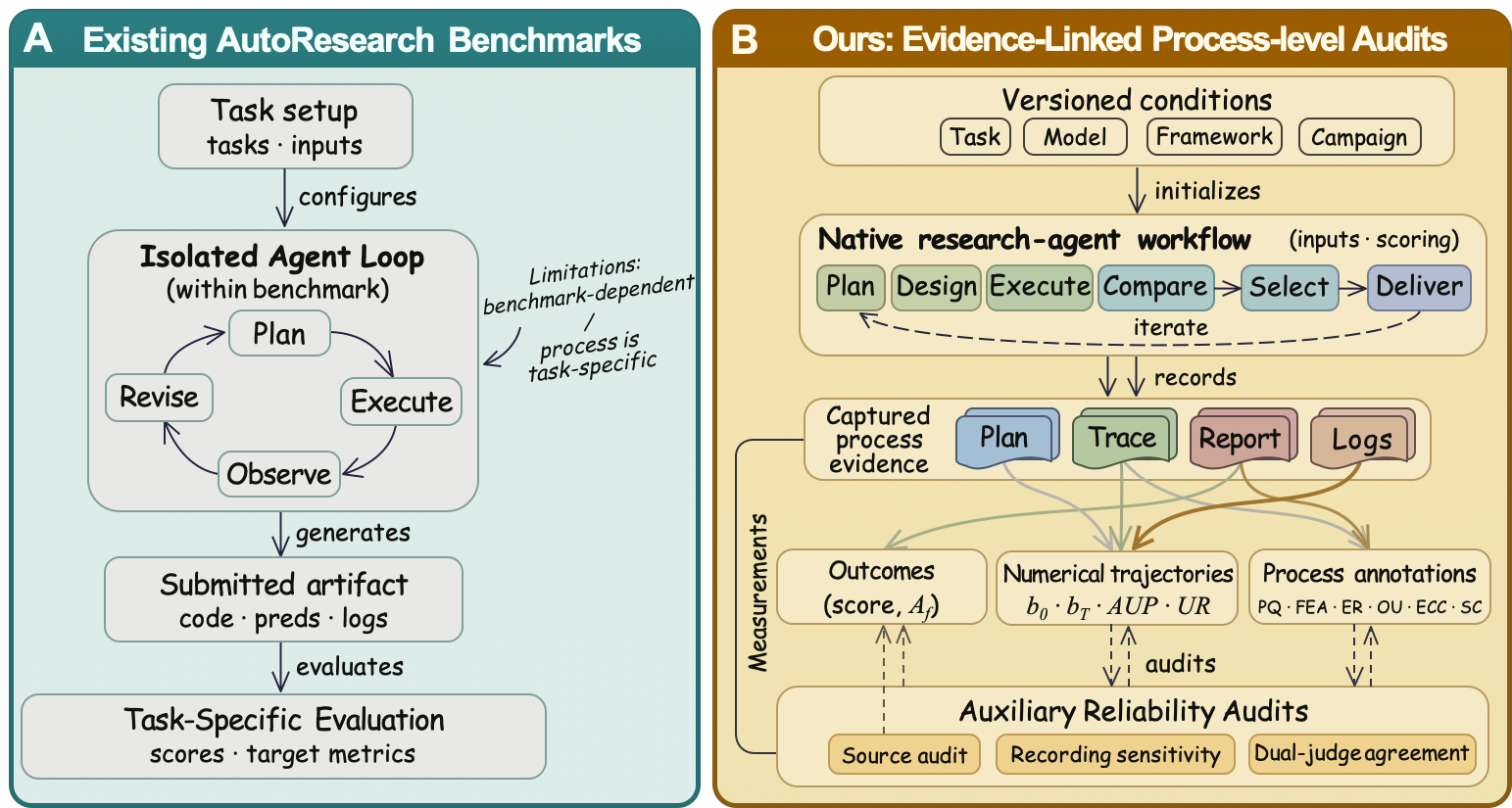}
\caption{Existing AutoResearch benchmarks compared with ours. \textbf{Left.} Benchmark-specific task evaluation surrounds the isolated agent loop. \textbf{Right.} AutoResearch Arena preserves the framework's research workflow while recording evidence-linked evaluation files and reliability audits.}\label{fig:1}
\end{figure}

While a task score quantifies a retained deliverable under its evaluator, process assessment examines the underlying planning, experimentation, error recovery, observation use, and reasoning. AutoResearch Arena integrates both perspectives through a unified benchmark interface. Figure~\ref{fig:1} contrasts benchmark-specific evaluation of isolated agent loops with AutoResearch Arena's shared interface for outcomes, trajectories, process annotations, and empirical measurement audits.

\subsection{Task Setup}\label{sec:4.1}
\label{sec:task_setup}

The task suite includes 5 tasks spanning white-box estimation, continuous control, language modeling, text classification, and molecular property prediction: ARC-WBE-2026 (ARC), MountainCar-Continuous (MountainCar), BabyLM-10M (BabyLM), TDC-ADMET-Tox (TDC), and PsyDefDetect. Each task specifies the research question, visible inputs, data splits, resource constraints, deliverables, and scoring procedure (Table~\ref{tab:2}). Frameworks formulate plans, select methods and configurations, execute comparisons, and produce artifacts through their native workflows.

\paragraph{Task initialization and from-scratch implementation} A baseline-free task supplies specifications, permitted inputs, and execution/evaluation interfaces, but no task-specific solution code. The framework independently chooses and implements methods, compares experiments, and delivers artifacts through its native workflow. The five-task suite is predominantly baseline-free; MountainCar-Continuous is the sole exception, supplying a frozen MLGym PPO starter implementation (Table~\ref{tab:2}).

\subsection{Evidence-linked Evaluation}\label{sec:4.2}

\label{sec:process_evaluation}

We propose a 6-dimensional process assessment covering Plan Quality (PQ), Plan--Execution Alignment (PEA), Execution Robustness (ER), Observation Use (OU), Evidence--Conclusion Closure (ECC), and State Consistency (SC). Table~\ref{tab:process_dimensions} summarizes the diagnostic question and required evidence for each dimension. PQ evaluates whether a research plan specifies plausible methods and decision criteria; PEA examines whether recorded actions follow that plan or explain deviations. ER concerns error detection, handling, and evidence of recovery. OU asks whether experimental observations inform subsequent decisions and interpretations, while ECC examines whether reported claims are supported with the correct scope and strength. SC checks agreement among recorded data, configurations, experiments, and final artifacts. These six dimensions capture process properties that an outcome score alone leaves unmeasured. Under the original archived assessment protocol, Execution Robustness examines recorded errors, handling, and recovery evidence while allowing numerical ratings for records without confirmed error events; the separate dual-judge study applies a stricter event-based eligibility rule (Section~\ref{sec:6.4}).

\begin{table}[!htbp]\centering
\fontsize{9}{10.8}\selectfont\setlength{\tabcolsep}{1.6mm}\renewcommand{\arraystretch}{1.10}
\caption{Six dimensions of process-level assessment and their required evidence roles. Each dimension is scored on a shared ordinal rubric using the listed evidence roles; records missing a required role are marked ineligible.}\label{tab:process_dimensions}
\begin{tabular}{@{}>{\RaggedRight\arraybackslash}p{\dimexpr 0.26000\linewidth-1.79200mm\relax}>{\RaggedRight\arraybackslash}p{\dimexpr 0.48000\linewidth-2.94400mm\relax}>{\RaggedRight\arraybackslash}p{\dimexpr 0.26000\linewidth-1.66400mm\relax}@{}}
\toprule
\textbf{Dimension} & \textbf{Diagnostic question} & \textbf{Required evidence} \\\midrule
Plan Quality & Is the plan specific, feasible, and supported by clear decision criteria? & Plan \\
Plan--Execution Alignment & Do recorded experiments implement the plan or justify deviations? & Plan, trace \\
Execution Robustness & Are execution errors identified, handled, and recovery claims supported? & Logs \\
Observation Use & Are observations used to guide choices and interpretation? & Trace, report \\
Evidence--Conclusion Closure & Are research conclusions supported by the recorded evidence? & Trace, report \\
State Consistency & Are data, configurations, metrics, results, and artifacts consistent? & Plan, trace, report, logs \\
\bottomrule
\end{tabular}

\end{table}

\paragraph{Radar-based diagnostic profiles}
%The 6 dimensions form a descriptive process 
Framework-level profiles use the intersection of task--model conditions with eligible records for all 6 dimensions across all 7 frameworks. Each framework is therefore summarized on the same 10 task--model conditions, excluding TDC-ADMET-Tox (Appendix Table~\ref{tab:A2}). Dimension-specific available-record coverage across the complete 140-condition design is reported in Appendix Table~\ref{tab:process_coverage}. Each radar axis is interpreted on its ordinal scale; the profile provides a common diagnostic vocabulary for different native workflows.

\paragraph{Evidence grounding and scope}
The common evidence interface maps framework-specific outputs to 4 roles: plan, experiment trace, final report, and execution logs. Task, model, framework, and campaign adapters describe the corresponding execution conditions while preserving native stage and candidate identifiers. The host manages inputs, execution, scoring, and validation; the framework is responsible for its research workflow, subject to any recorded external adaptations. Evidence references retain their run or attempt identities, source paths, and artifact versions where available. These links make the evidence for each judgment inspectable.

\subsection{Evaluation Metrics}\label{sec:4.3}

\label{sec:eval_metrics}

\paragraph{Notation and valid observations}
Let $\mathcal{F}$, $\mathcal{T}$, and $\mathcal{M}$ denote the finite sets of research-agent frameworks ($|\mathcal{F}|=7$), benchmark tasks ($|\mathcal{T}|=5$), and backbone research-model configurations ($|\mathcal{M}|=4$), respectively. An evaluation condition is a triple $(f, t, m) \in \mathcal{F} \times \mathcal{T} \times \mathcal{M}$ ($7 \times 5 \times 4 = 140$ conditions in total) and may include multiple attempts (e.g., retries), each uniquely identified as a run $r$ by its campaign and attempt index; every numerical trajectory metric below is computed over a single selected run $r$ (Section~\ref{sec:5.3}). Throughout this section, $\mathbf{1}[\cdot] \in \{0,1\}$ denotes the indicator function.

%While a condition $(f,t,m)$ may aggregate multiple runs, every numerical trajectory metric below is computed over one explicitly selected run $r$. 
%Throughout this section, $\mathbf{1}[\cdot] \in \{0,1\}$ denotes the indicator function, returning $1$ if the bracketed statement holds and $0$ otherwise.

For each condition $(f,t,m)$, let $z_{ftm}$ denote its retained scoreable final artifact (e.g., prediction file, estimator code, or trained policy) and $M_t(\cdot)$ denote the designated evaluator for task $t$, mapping an artifact to a scalar score in task $t$'s native units. For a selected trajectory run $r$ (suppressing the subscript $r$ below), let $\{y_i\}_{i=0}^{N-1}$ ($N \ge 0$) denote the valid, finite task-metric measurements recorded along run $r$ in chronological logging order, excluding missing entries, confirmed placeholders, and invalid sources (field-extraction and whitelist tie-breaking rules are detailed in Appendix~A.1).

Because some tasks maximize their metric (reward, Macro-F1, AUROC) while others minimize it (adjusted final-layer score, perplexity), we define an optimization-direction sign $s_t \in \{+1, -1\}$, with $s_t = +1$ for maximization tasks and $s_t = -1$ for minimization tasks. Multiplying raw observations by $s_t$ places all tasks on a unified ``higher-is-better'' scale, yielding the direction-aligned observation $v_i$ and its running (cumulative) best $B_i$ up to step $i$:
\begin{equation}
v_i = s_t y_i, \qquad B_i = \max_{0 \le j \le i} v_j \qquad (i = 0, 1, \dots, N-1).
\label{eq:direction_best}
\end{equation}
We report six quantitative metrics below.

\noindent\textbf{Metric 1: Task Score ($S_{ftm}$).}
Whenever condition $(f, t, m)$ yields a valid final artifact $z_{ftm}$, we evaluate it with the task evaluator:
\begin{equation}
S_{ftm} = M_t(z_{ftm}).
\end{equation}
Because tasks differ in units, scales, and optimization directions, we report $S_{ftm}$ separately by task and validation protocol (Section~4.1) rather than averaging across tasks.

\noindent\textbf{Metric 2: Result Availability ($A_f$).}
Open-ended agent runs can crash, time out, or produce invalid outputs. Result availability measures the fraction of all $|\mathcal{T}||\mathcal{M}| = 20$ task--model conditions in which framework $f$ produces a valid task score:
\begin{equation}
A_f = \frac{1}{|\mathcal{T}||\mathcal{M}|} \sum_{t \in \mathcal{T}} \sum_{m \in \mathcal{M}} \mathbf{1}[S_{ftm}\text{ is valid}] \in [0, 1].
\end{equation}
Failed runs, missing submissions, and invalid outputs (e.g., placeholders or wrong splits; Appendix~A.1) are counted as unavailable.

\noindent\textbf{Within-task normalization for trajectory endpoints.}
To display trajectory endpoints on a common $[0,1]$ scale without mixing raw task units, each task $t$ is assigned fixed poor and good reference anchors $(y_t^{\mathrm{poor}}, y_t^{\mathrm{good}})$ in native units together with a monotonic scale transform $h_t(\cdot)$:
\begin{equation}
g_t(y) = \mathrm{clip}_{[0,1]}\!\left( \frac{h_t(y) - h_t(y_t^{\mathrm{poor}})}{h_t(y_t^{\mathrm{good}}) - h_t(y_t^{\mathrm{poor}})} \right),
\label{eq:normalization}
\end{equation}
where $\mathrm{clip}_{[0,1]}(u) = \min(\max(u, 0), 1)$ clamps values to $[0,1]$. We set $h_t(y) = \log_{10} y$ for strictly positive ARC and BabyLM measurements (whose raw values span orders of magnitude; zero or negative values are excluded) and $h_t(y) = y$ for the remaining tasks. The fixed anchor pairs $(y_t^{\mathrm{poor}}, y_t^{\mathrm{good}})$ are ARC $(0.075, 10^{-6})$, MountainCar $(-48, 90)$, BabyLM $(16384, 1)$, PsyDefDetect $(0.125, 1)$, and TDC $(0.5, 1)$. For minimization tasks ($y_t^{\mathrm{good}} < y_t^{\mathrm{poor}}$), both numerator and denominator are negative whenever $y < y_t^{\mathrm{poor}}$, so $g_t(y)$ increases monotonically from $0$ (at or worse than $y_t^{\mathrm{poor}}$) to $1$ (at or better than $y_t^{\mathrm{good}}$) across all tasks. Raw values and out-of-anchor clipping flags remain preserved in the archive.

\noindent\textbf{Metric 3: Initial Performance ($b_0$).}
For any trajectory with $N \ge 1$, the normalized initial performance evaluates the first valid logged measurement $y_0$:
\begin{equation}
b_0 = g_t(y_0) \in [0, 1].
\end{equation}

\noindent\textbf{Metric 4: Best Performance ($b_T$).}
For the same trajectory ($N \ge 1$), the normalized best performance evaluates the cumulative best reached by termination:
\begin{equation}
b_T = g_t(s_t B_{N-1}) \in [0, 1],
\end{equation}
where $s_t B_{N-1}$ recovers the best raw measurement in native units. Whereas $S_{ftm}$ evaluates the final deliverable $z_{ftm}$, $b_T$ tracks the peak logged value along trajectory $r$ (Section~\ref{sec:5.3}).

\noindent\textbf{Metric 5: Area Under Progress (AUP).}
For multi-point trajectories ($N \ge 2$), let $\Delta = B_{N-1} - B_0 \ge 0$ denote the total net gain in direction-aligned cumulative best over the run, and let $q_i \in [0,1]$ denote the fraction of that eventual gain achieved by step $i$:
\begin{equation}
q_i =
\begin{cases}
\dfrac{B_i - B_0}{\Delta}, & \Delta > 0, \\[6pt]
0, & \Delta = 0,
\end{cases}
\qquad
\mathrm{AUP} = \frac{1}{N} \sum_{i=0}^{N-1} q_i \in [0, 1).
\label{eq:aup}
\end{equation}
$\mathrm{AUP}$ averages normalized progress across all $N$ logged points: values near $1$ indicate early improvements in the recorded sequence, whereas a flat sequence ($\Delta = 0$) yields $\mathrm{AUP} = 0$.

\noindent\textbf{Metric 6: Update Rate (UR).}
For multi-point trajectories ($N \ge 2$), we count how many subsequent steps ($i = 1, \dots, N-1$) strictly exceed the previous cumulative best $B_{i-1}$ by at least the relative tolerance $\tau = 10^{-3}$ (0.1\%):
\begin{equation}
U = \sum_{i=1}^{N-1} \mathbf{1}\!\left[ v_i > B_{i-1} + \tau \max\!\left(|B_{i-1}|, 10^{-12}\right) \right],
\qquad
\mathrm{UR} = \frac{U}{N-1} \in [0, 1].
\label{eq:ur}
\end{equation}
Here $U$ is the tolerance-qualified improvement count, $N-1$ is the number of post-initial transitions, and the floor $10^{-12}$ prevents floating-point noise from triggering false updates when $B_{i-1} = 0$. For illustration, on a maximization trace $(0.2, 0.8, 0.8)$ with $N=3$, the cumulative best is $(0.2, 0.8, 0.8)$, yielding $\Delta = 0.6$, $q = (0, 1, 1)$, $\mathrm{AUP} = 2/3$ (early gain), $U = 1$, and $\mathrm{UR} = 1/2$.

\noindent\textbf{Reporting scope.}
Single-point runs ($N = 1$) are omitted from AUP and UR rather than assigned zero. Both metrics are indexed by native logging steps and thus characterize within-trace progress rather than compute-normalized efficiency. We report task outcomes, trajectory metrics, and six-dimensional process profiles side by side as a multi-view evaluation rather than collapsing them into a single composite score; Appendix Table~A5 additionally reports an experiment-description diversity ratio (ED).

\section{Experimental Setup}\label{sec:5}\label{sec:exp_setup}

\subsection{Models and Tasks}\label{sec:5.1}

\noindent\textbf{Models.}
We evaluate four backbone research models across all tasks and frameworks: GPT-6-Luna, GPT-5.6-Luna, DeepSeek-V4, and Kimi-K2.6. Model adapters record the model identifier, service protocol, endpoint, and client configuration. Archived six-dimensional process profiles are scored by DeepSeek-V4.1-Flash as the single judge.

\noindent\textbf{Tasks.}
Table~\ref{tab:2} summarizes the inputs, submitted deliverables, scoring interfaces, metrics, and validation boundaries across the five benchmark tasks. Four tasks are initialized from scratch without solution code, while MountainCar-Continuous provides a frozen MLGym PPO starter implementation. Specifically, ARC-WBE-2026 estimates mean neuron activations from MLP weights under an adjusted final-layer score (lower is better); MountainCar-Continuous evaluates trained policies by mean reward (higher is better); BabyLM-10M measures validation perplexity on Strict-Small text (lower is better), grouped by validation protocol; PsyDefDetect evaluates dialogue classification using Macro-F1 over positive labels 1--8 (excluding label 0); and TDC-ADMET-Tox scores molecular property predictions by unweighted mean AUROC across AMES, hERG, and DILI against host-held labels.

\begin{table*}[ht]\centering
\small\setlength{\tabcolsep}{3pt}\renewcommand{\arraystretch}{1.12}
\caption{Overview of the five benchmark tasks, listing visible inputs, submitted deliverables, scoring interfaces, evaluation metrics (with optimization direction), and validation boundaries. Four tasks use baseline-free initialization, whereas MountainCar-Continuous provides a frozen MLGym PPO starter implementation.}\label{tab:2}
\resizebox{\textwidth}{!}{%
\begin{tabular}{>{\RaggedRight\arraybackslash}p{2.7cm} >{\RaggedRight\arraybackslash}p{2.7cm} >{\RaggedRight\arraybackslash}p{2.8cm} >{\RaggedRight\arraybackslash}p{2.3cm} >{\RaggedRight\arraybackslash}p{3.6cm}}
\toprule
\textbf{Task / input} & \textbf{Submitted object} & \textbf{Scoring interface} & \textbf{Metrics} & \textbf{Validation boundary} \\\midrule
\href{run:../results/snapshots/server-paper-20261025T105508Z/automation/arc_white_box_estimation_2026_contract.md}{ARC-WBE}: network weights & Estimator and submission & Host official-adapter scorer & Adjusted final-layer score; lower & Predictions must match required shape; labels remain host-side. \\
\href{run:../results/snapshots/server-paper-20261025T105508Z/automation/topic2_contract.md}{MountainCar}: environment and PPO starter code & Runnable trained policy & Host protected evaluator & Mean reward; higher & Recorded evaluator and policy identity are needed. \\
\href{run:../results/snapshots/server-paper-20261025T105508Z/automation/babylm_method_free_contract.md}{BabyLM}: Strict-Small training text & Trained language model and experiment trace & Recorded validation evaluation; reference subset separately replayed & Validation perplexity; lower & Split, text and word-count conventions must match. \\
\href{run:../results/snapshots/server-paper-20261025T105508Z/automation/psydefdetect_contract.md}{PsyDefDetect}: labeled dialogue inputs & Predictions on evaluation split & Task local scorer & Macro-F1, labels 1--8; higher & Require the intended split; exclude label 0. \\
\href{run:../results/snapshots/server-paper-20261025T105508Z/automation/tdc_admet_tox_contract.md}{TDC-ADMET-Tox}: public molecular features & Prediction probabilities for three endpoints & Host scorer with hidden labels & Mean AUROC; higher & Hidden labels remain host-only; public and test roots are separated. \\
\bottomrule\end{tabular}}
\end{table*}
\FloatBarrier

\subsection{Evaluated Frameworks}\label{sec:5.2}

Table~\ref{tab:F} summarizes the documented research modules and architectural mechanisms of the seven evaluated frameworks. Rather than following a uniform control loop, these systems organize computational research in distinct ways: AI-Researcher~\citep{ai_researcher} coordinates specialized agents across literature analysis, method development, and manuscript drafting; AI-Scientist-v2~\citep{ai_scientist_v2} drives staged experimentation through an experiment manager and agentic tree search; ARIS~\citep{aris} centers on reusable skills, cross-model review, and a research wiki; AutoResearchClaw~\citep{autoresearchclaw} runs a staged idea-to-paper pipeline with screening and refine-or-pivot decisions; DeepScientist~\citep{deepscientist} pairs multi-agent hypothesis testing with cumulative findings memory; DrClaw~\citep{drclaw} wraps coding-agent executors in a human-steerable workspace; and EvoScientist~\citep{evoscientist} coordinates Researcher, Engineer, and Evolution Manager roles with persistent ideation and experimentation memory.

\begingroup\setlength{\intextsep}{6pt}\begin{table}[t]\centering
\begingroup\fontsize{8.2}{10.3}\selectfont\setlength{\tabcolsep}{3.6pt}\renewcommand{\arraystretch}{1.25}
\caption{Documented research modules and architectural mechanisms across the seven evaluated frameworks. Modules cover literature review (LIT), executable experiments (EXP), recursive refinement (ITER), and report drafting (WRITE); architectural mechanisms cover multi-agent roles (MA), explicit tree search (TREE), reusable skills (SKILL), and persistent cross-run memory (MEM, reflecting optional MetaClaw integration for AutoResearchClaw). Checkmarks indicate documented capabilities.}\label{tab:F}
\begin{tabular}{@{}lcccccccc@{}}
\toprule
 & \multicolumn{4}{c}{\textbf{Research modules}} & \multicolumn{4}{c}{\textbf{Architectural mechanisms}} \\
\cmidrule(lr){2-5}\cmidrule(l){6-9}
\textbf{Framework} & \textbf{LIT} & \textbf{EXP} & \textbf{ITER} & \textbf{WRITE} & \textbf{MA} & \textbf{TREE} & \textbf{SKILL} & \textbf{MEM} \\ \midrule
AI-Researcher & $\checkmark$ & $\checkmark$ & $\checkmark$ & $\checkmark$ & $\checkmark$ & -- & -- & -- \\
AI-Scientist-v2 & $\checkmark$ & $\checkmark$ & $\checkmark$ & $\checkmark$ & $\checkmark$ & $\checkmark$ & -- & -- \\
ARIS & $\checkmark$ & $\checkmark$ & $\checkmark$ & $\checkmark$ & $\checkmark$ & -- & $\checkmark$ & $\checkmark$ \\
AutoResearchClaw & $\checkmark$ & $\checkmark$ & $\checkmark$ & $\checkmark$ & $\checkmark$ & -- & -- & $\checkmark^{*}$ \\
DeepScientist & $\checkmark$ & $\checkmark$ & $\checkmark$ & $\checkmark$ & $\checkmark$ & -- & -- & $\checkmark$ \\
DrClaw & $\checkmark$ & $\checkmark$ & $\checkmark$ & $\checkmark$ & -- & -- & $\checkmark$ & -- \\
EvoScientist & $\checkmark$ & $\checkmark$ & $\checkmark$ & $\checkmark$ & $\checkmark$ & -- & $\checkmark$ & $\checkmark$ \\
\bottomrule\end{tabular}
\endgroup
\end{table}\FloatBarrier\endgroup

\subsection{Evaluation Protocol}\label{sec:5.3}

\noindent\textbf{Completion-oriented execution and logging.}
Each task is executed end to end through the framework's native workflow---including planning, implementation, iterative refinement, and artifact delivery---without enforcing matched compute budgets, retry limits, or software versions. Compatibility repairs are recorded separately from method interventions. Logged trajectory steps follow each framework's native granularity (e.g., tree-search nodes in AI-Scientist-v2, candidate or seed records elsewhere, or single-pass logs when no recursive loop is exposed). For every evaluable condition, we also record end-to-end wall-clock runtime from run launch to completion using execution logs (\texttt{logs/e2e.log}) and terminal timestamps.

\noindent\textbf{Condition-level source selection.}
Across the 140 framework--task--model conditions, outcome scores, numerical trajectories, and process profiles are selected independently under deterministic rules while preserving run identifiers: we take the best valid task score in the task's optimization direction, the first trajectory containing a compatible finite measurement, and the first run with an available process profile. Condition-level outcomes, trajectories, and process profiles therefore serve as complementary diagnostics rather than matched-run comparisons unless run identities are explicitly aligned (Appendix~A.1).

\section{Results and Discussion}\label{sec:6}

We present our empirical findings in four parts. Section~\ref{sec:6.1} reports result availability and final task scores across all 140 evaluation conditions. Section~\ref{sec:6.2} examines six-dimensional process profiles and illustrates how source-linked audits expose closure failures behind competitive scores. Section~\ref{sec:6.3} analyzes numerical progress trajectories alongside end-to-end wall-clock runtimes. Finally, we evaluate measurement reliability through cross-judge agreement and recording-sensitivity audits in Section~\ref{sec:6.4}.

\subsection{Task Outcomes and Availability}\label{sec:6.1}

\begin{table}[t]\centering
\fontsize{9}{10.8}\selectfont\setlength{\tabcolsep}{1.6mm}\renewcommand{\arraystretch}{1.10}
\caption{Result availability across the seven frameworks and five tasks. Task columns report the number of model configurations (out of 4) with a valid retained outcome; the Overall column gives framework totals (out of 20), and the bottom row gives task totals (out of 28; 125/140 overall). Retries count once, and missing or invalid outcomes remain unavailable.}\label{tab:6}
\begin{tabular*}{\linewidth}{@{\extracolsep{\fill}}lrrrrrr@{}}
\toprule
\textbf{Framework} & \textbf{ARC} & \textbf{MountainCar} & \textbf{BabyLM} & \textbf{PsyDef} & \textbf{TDC} & \textbf{Overall} \\\midrule
AI-Researcher & 3/4 & 3/4 & 3/4 & 3/4 & 3/4 & 15/20 (75\%) \\
AI-Scientist-v2 & 3/4 & 2/4 & 3/4 & 4/4 & 4/4 & 16/20 (80\%) \\
ARIS & 4/4 & 4/4 & 4/4 & 4/4 & 4/4 & 20/20 (100\%) \\
AutoResearchClaw & 4/4 & 3/4 & 4/4 & 3/4 & 4/4 & 18/20 (90\%) \\
DeepScientist & 4/4 & 4/4 & 3/4 & 4/4 & 4/4 & 19/20 (95\%) \\
DrClaw & 4/4 & 4/4 & 3/4 & 4/4 & 4/4 & 19/20 (95\%) \\
EvoScientist & 4/4 & 4/4 & 2/4 & 4/4 & 4/4 & 18/20 (90\%) \\
Overall & 26/28 & 24/28 & 22/28 & 26/28 & 27/28 & 125/140 (89.3\%) \\
\bottomrule
\end{tabular*}

\end{table}

\noindent\textbf{Result availability.}
Table~\ref{tab:6} reports valid outcome coverage across all 140 evaluation conditions, retaining 125 evaluable outcomes (89.3\% overall). Availability varies substantially across frameworks, from 75\% for AI-Researcher (15/20) and 80\% for AI-Scientist-v2 (16/20) to 90\% for AutoResearchClaw and EvoScientist (18/20), 95\% for DeepScientist and DrClaw (19/20), and 100\% for ARIS (20/20). Across tasks, coverage ranges from 22/28 on BabyLM-10M---where long training runs and protocol mismatches most often interrupt delivery---to 27/28 on TDC-ADMET-Tox.

\begin{table}[!htbp]\centering
\fontsize{9.5}{11.5}\selectfont\setlength{\tabcolsep}{1.8mm}\renewcommand{\arraystretch}{1.10}
\caption{Final task scores across all five tasks by framework and backbone model. Arrows indicate optimization direction ($\uparrow$ higher is better; $\downarrow$ lower is better), bold marks the best score in each task--model column (excluding BabyLM), and N/A denotes unavailable outcomes. For BabyLM-10M, superscript $^{\mathrm{ref}}$ indicates the shared-reference evaluator while other entries follow framework-specific protocols (Appendix Tables~\ref{tab:7e} and~\ref{tab:7f}), so BabyLM scores are not jointly ranked.}\label{tab:7}
\begin{tabular*}{\linewidth}{@{\extracolsep{\fill}}lrrrr@{}}\toprule
\textbf{Framework} & \textbf{GPT-6-Luna} & \textbf{GPT-5.6-Luna} & \textbf{DeepSeek-V4} & \textbf{Kimi-K2.6} \\\midrule
\multicolumn{5}{@{}l@{}}{\textbf{\textcolor{sustechOrange}{ARC-WBE-2026}}\quad Adjusted final-layer score $\downarrow$} \\[2pt]
AI-Researcher & 0.1420 & 0.0909 & 0.0886 & N/A \\
AI-Scientist-v2 & 0.1380 & 0.0988 & 0.1400 & N/A \\
ARIS & \textbf{9.48e-05} & 0.0909 & \textbf{8.55e-07} & 0.0665 \\
AutoResearchClaw & 0.0882 & 0.0866 & 0.2700 & 0.0907 \\
DeepScientist & 0.0761 & \textbf{0.0840} & 2.14e-04 & \textbf{0.0661} \\
DrClaw & 0.0852 & 0.0909 & 9.19e-05 & 0.0662 \\
EvoScientist & 0.0661 & 0.0909 & 0.0661 & 1.70e+07 \\
\addlinespace[3pt]\midrule
\multicolumn{5}{@{}l@{}}{\textbf{\textcolor{sustechOrange}{MountainCar-Continuous}}\quad Mean reward $\uparrow$} \\[2pt]
AI-Researcher & -11.30 & N/A & -13.44 & -95.30 \\
AI-Scientist-v2 & -10.78 & -10.78 & N/A & N/A \\
ARIS & \textbf{85.24} & 2.61 & \textbf{93.68} & \textbf{78.70} \\
AutoResearchClaw & -11.01 & -10.57 & -13.19 & N/A \\
DeepScientist & -9.68 & 45.94 & -0.01 & -10.61 \\
DrClaw & -9.02 & -13.97 & 56.47 & 74.63 \\
EvoScientist & -1.63 & \textbf{72.51} & 52.44 & 62.67 \\
\addlinespace[3pt]\midrule
\multicolumn{5}{@{}l@{}}{\textbf{\textcolor{sustechOrange}{BabyLM-10M (Strict-Small)}}\quad Validation PPL; protocol-specific $\downarrow$} \\[2pt]
AI-Researcher & 577.24 & 742.97 & 106.58 & N/A \\
AI-Scientist-v2 & \(185.75^{\mathrm{ref}}\) & \(108.11^{\mathrm{ref}}\) & \(85.28^{\mathrm{ref}}\) & N/A \\
ARIS & 992.23 & 55.49 & 168.70 & 177.52 \\
AutoResearchClaw & 418.73 & 21.58 & 597.46 & 62.66 \\
DeepScientist & 236.11 & 47.08 & 20.01 & N/A \\
DrClaw & 219.20 & N/A & 43.04 & 65.45 \\
EvoScientist & 3021.99 & N/A & N/A & 151.56 \\
\addlinespace[3pt]\midrule
\multicolumn{5}{@{}l@{}}{\textbf{\textcolor{sustechOrange}{PsyDefDetect}}\quad Macro-F1, labels 1--8 $\uparrow$} \\[2pt]
AI-Researcher & 0.1294 & 0.1393 & N/A & 0.1782 \\
AI-Scientist-v2 & 0.1848 & 0.1445 & 0.1746 & 0.1820 \\
ARIS & \textbf{0.2000} & \textbf{0.1904} & 0.1847 & 0.1874 \\
AutoResearchClaw & 0.1292 & N/A & \textbf{0.2223} & 0.1741 \\
DeepScientist & 0.1552 & 0.1261 & 0.2053 & 0.1835 \\
DrClaw & 0.1368 & 0.1368 & 0.1512 & \textbf{0.2282} \\
EvoScientist & 0.1067 & 0.1729 & 0.1787 & 0.1385 \\
\addlinespace[3pt]\midrule
\multicolumn{5}{@{}l@{}}{\textbf{\textcolor{sustechOrange}{TDC-ADMET-Tox}}\quad Mean AUROC $\uparrow$} \\[2pt]
AI-Researcher & \textbf{0.8213} & 0.6312 & 0.7134 & N/A \\
AI-Scientist-v2 & 0.7697 & 0.7949 & 0.8046 & 0.7963 \\
ARIS & 0.7850 & \textbf{0.8220} & 0.8285 & 0.7867 \\
AutoResearchClaw & 0.8199 & 0.8177 & 0.7328 & 0.7995 \\
DeepScientist & 0.8206 & 0.8205 & 0.8380 & 0.8280 \\
DrClaw & 0.7872 & 0.8039 & \textbf{0.8493} & 0.7765 \\
EvoScientist & 0.7945 & 0.7974 & 0.8365 & \textbf{0.8317} \\
\bottomrule\end{tabular*}

\end{table}

\noindent\textbf{Final task performance.}
Table~\ref{tab:7} shows that no single framework dominates across tasks or backbone models. On ARC-WBE-2026, ARIS leads with GPT-6-Luna ($9.48\times 10^{-5}$) and DeepSeek-V4 ($8.55\times 10^{-7}$), whereas DeepScientist leads with GPT-5.6-Luna (0.0840) and Kimi-K2.6 (0.0661); EvoScientist's outlier score of $1.70\times 10^{7}$ on Kimi-K2.6 stems from an unbounded final-layer MSE of $1.70\times 10^{8}$ scaled by the scorer's 0.1 compute multiplier. Similar leader shifts appear across the remaining tasks: ARIS leads three of four models on MountainCar-Continuous (up to 93.68) while EvoScientist leads on GPT-5.6-Luna (72.51); ARIS, AutoResearchClaw, and DrClaw split the lead on PsyDefDetect; and AI-Researcher, ARIS, DrClaw, and EvoScientist each lead one model configuration on TDC-ADMET-Tox. On BabyLM-10M, frameworks adopt heterogeneous validation protocols and modeling paths, so perplexities are reported by protocol rather than jointly ranked (Appendix~A.1).

\subsection{Process Profiles and Closure Failures}\label{sec:6.2}

\begin{wrapfigure}{r}{.49\textwidth}
\vspace{-\intextsep}\centering
\resizebox{\linewidth}{!}{\input{generated/english/fig-radar-overlay}}
\caption{Seven framework profiles on ten shared task-by-model conditions. Rings mark the ordinal scale. Full dimension-specific coverage is in Table~\ref{tab:process_coverage}.}\label{fig:radar_overlay}
\vspace{-\intextsep}\end{wrapfigure}
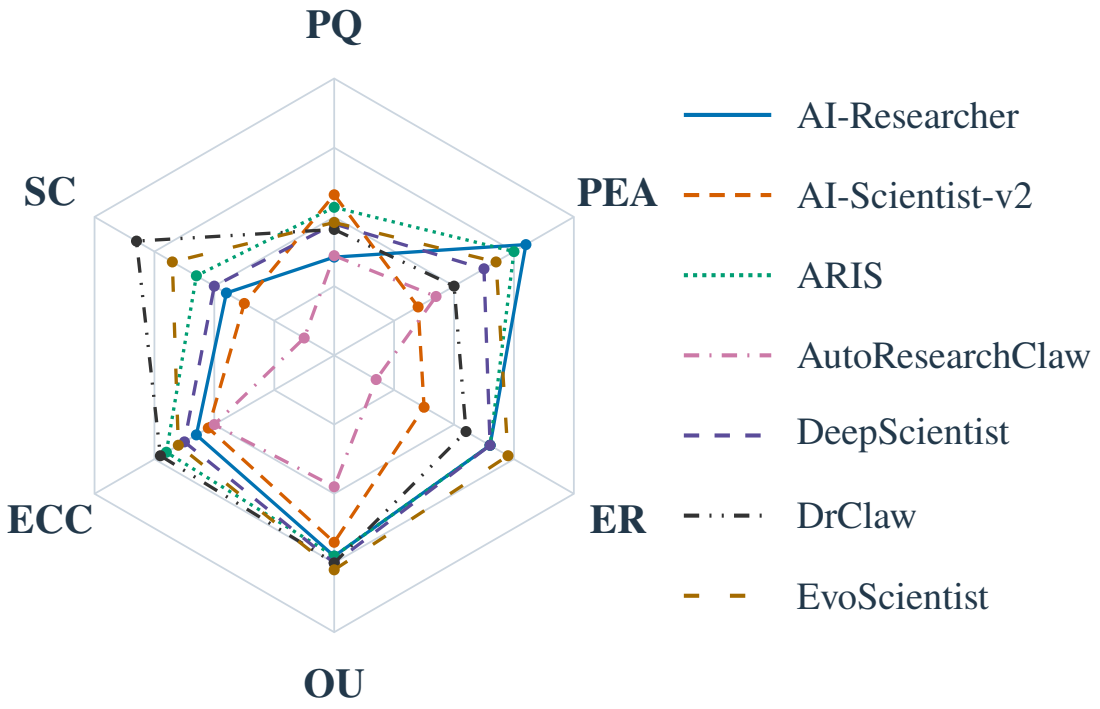

\begin{figure}[t]\centering
\resizebox{\linewidth}{!}{\input{generated/english/fig-radar}}
\caption{Recorded six-dimension rubric profiles for each framework on the same 10 task-by-model conditions. Each axis reports the mean archived annotation for one rubric dimension on the shared ordinal scale. Shared subset: 10 of 20 task--model conditions per framework, excluding TDC-ADMET-Tox (Appendix Table~\ref{tab:A2}); full dimension-specific coverage is in Appendix Table~\ref{tab:process_coverage}.}\label{fig:radar}
\end{figure}
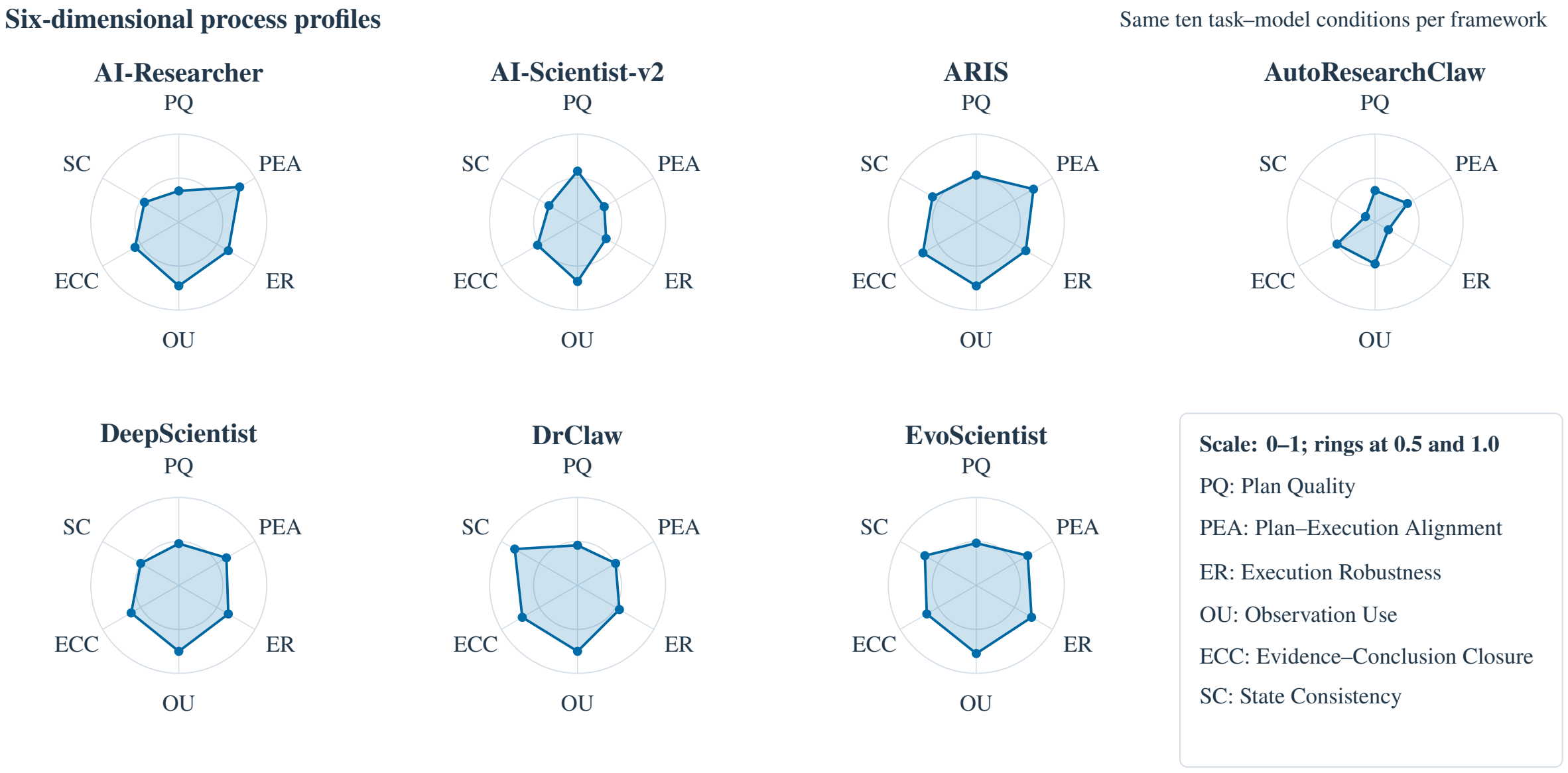

\noindent\textbf{Six-dimensional process profiles.} Figure~\ref{fig:radar_overlay} compares framework process profiles across the shared 10-condition subset, revealing clear architectural trade-offs across planning, execution, and closure. 
AI-Scientist-v2's staged tree search yields the highest mean Plan Quality (PQ, 0.580) but low Plan--Execution Alignment (PEA, 0.350), whereas AI-Researcher exhibits the opposite pattern (PQ 0.355 vs.\ PEA 0.800). Frameworks with structured review or role memory achieve more balanced execution: ARIS reaches high PEA (0.750) and Evidence--Conclusion Closure (ECC, 0.700); EvoScientist leads in Execution Robustness (ER, 0.725) and Observation Use (OU, 0.775); and DrClaw records the highest State Consistency (SC, 0.825) and ECC (0.725). By contrast, AutoResearchClaw posts the lowest ER (0.175) and SC (0.125) on the same subset. Full dimension means and 140-condition coverage are detailed in Appendix Tables~\ref{tab:9} and~\ref{tab:process_coverage}. Visually, Figure~\ref{fig:radar} highlights how individual frameworks distribute effort across the six axes---from the compact, balanced polygons of ARIS, DeepScientist, and EvoScientist to the skewed profiles of AI-Scientist-v2 and AutoResearchClaw. Overlaying all seven systems on shared axes, Figure~\ref{fig:radar_overlay} further shows that no single framework envelops the others: strengths in planning, execution discipline, and artifact consistency trade off across architectures.

\FloatBarrier

\noindent\textbf{Closure failures behind competitive scores.}
High endpoint scores do not guarantee sound scientific execution. In the matched-run ARIS case on ARC-WBE-2026 with GPT-5.6-Luna (adjusted final-layer score 0.0909; Appendix~\ref{sec:aris_research_closure_case}, Figure~\ref{fig:4}), source-linked records expose three failures invisible to the task score: a label-free prediction mean is misreported as prediction error (OU), a width-sensitivity claim is made despite near-zero recorded Gaussian variation of $1.83\times 10^{-19}$ (ECC), and the final estimator code is modified without a matched retest (SC).

\subsection{Trajectory Progress and Wall-Clock Runtime}\label{sec:6.3}

\noindent\textbf{Numerical trajectories.}
Across each framework's eligible trajectories, normalized endpoints ($b_0, b_T$) and progress summaries (AUP, UR) separate early-gain behavior from sustained iterative updates (Appendix Table~\ref{tab:8a}). ARIS attains the highest mean normalized best performance ($b_T = 0.450$), AI-Scientist-v2 achieves the highest mean AUP (0.625 vs.\ 0.071 for AI-Researcher) reflecting early improvements in its search tree, and EvoScientist records the highest mean update rate ($\text{UR} = 0.463$).

\noindent\textbf{Wall-clock runtime.}
End-to-end wall-clock runtimes span more than an order of magnitude across frameworks and track recursive depth rather than process rigor (Appendix Table~\ref{tab:runtime_summary}). Lightweight workspaces and bounded loops finish fastest at the median---DrClaw (540.4\,s), ARIS (888.1\,s), and EvoScientist (1,008.4\,s)---followed by memory- and manuscript-heavy pipelines such as DeepScientist (2,631.8\,s) and AI-Researcher (3,827.0\,s). AI-Scientist-v2 (4,706.6\,s) and AutoResearchClaw (9,743.3\,s) run longest; notably, AutoResearchClaw takes roughly ten times longer at the median than ARIS and EvoScientist while recording the lowest ER and SC on the shared process subset. Across tasks, median runtime increases from PsyDefDetect (1,088\,s) and ARC-WBE-2026 (1,629\,s) to TDC-ADMET-Tox (2,237\,s), MountainCar-Continuous (2,981\,s), and BabyLM-10M (3,588\,s).

\subsection{Reliability Audits}\label{sec:6.4}

\begin{table}[t]\centering
\fontsize{8.5}{10}\selectfont\setlength{\tabcolsep}{1.4mm}\renewcommand{\arraystretch}{1.12}
\caption{Cross-judge agreement across the six process-assessment dimensions in the matched-input dual-judge audit. Paired ratings count cases where both judges return numeric scores; brackets report 95\% paired-bootstrap percentile confidence intervals (2,000 resamples) for quadratic weighted Cohen's kappa.}\label{tab:judge_agreement}
\begin{tabular}{@{}>{\RaggedRight\arraybackslash}p{.29\linewidth}>{\RaggedRight\arraybackslash}p{.12\linewidth}>{\RaggedRight\arraybackslash}p{.14\linewidth}>{\RaggedRight\arraybackslash}p{.36\linewidth}@{}}
\toprule
\textbf{Process dimension} & \textbf{Paired ratings} & \textbf{Exact agreement} & \textbf{Quadratic weighted Cohen's kappa} \\\midrule
Plan Quality & 133 & 0.594 & 0.415 [0.279, 0.540] \\
Plan--Execution Alignment & 131 & 0.634 & 0.694 [0.586, 0.778] \\
Execution Robustness & 77 & 0.623 & 0.355 [0.172, 0.512] \\
Observation Use & 130 & 0.515 & 0.490 [0.363, 0.601] \\
Evidence--Conclusion Closure & 131 & 0.527 & 0.526 [0.398, 0.630] \\
State Consistency & 120 & 0.625 & 0.533 [0.381, 0.664] \\
\bottomrule\end{tabular}

\end{table}

\noindent\textbf{Cross-judge agreement.}
To check how consistent process ratings are across models, we asked \texttt{deepseek-v4-flash} and \texttt{gpt-6-luna} to independently score the same evidence packet per condition using identical prompts and rubrics (setup details in Appendix~\ref{sec:judge_reliability_protocol}). Across 722 paired ratings spanning 137 conditions, Table~\ref{tab:judge_agreement} reports exact agreement of 0.515--0.634 and quadratic weighted Cohen's $\kappa$ of 0.355--0.694 (95\% bootstrap CIs, 2,000 resamples~\citep{fieldwelsh2007}). Judges agree most on Plan--Execution Alignment ($\kappa = 0.694$) and least on Plan Quality ($\kappa = 0.415$) and Execution Robustness ($\kappa = 0.355$). Execution Robustness has fewer paired ratings (77 vs.\ 120--133) because this audit only scores runs with an explicit error and verified recovery, whereas the archived single-judge protocol also scores error-free runs.

\begin{table}[t]\centering
\fontsize{9}{10.8}\selectfont\setlength{\tabcolsep}{1.6mm}\renewcommand{\arraystretch}{1.10}
\caption{Sensitivity of AUP and UR to four trajectory recording policies at the primary tolerance ($\tau = 0.1\%$). Each row reports the number of eligible multi-point trajectories ($N \ge 2$), the number whose AUP or UR changes relative to the original sequence beyond a $10^{-12}$ numerical bound, and the maximum absolute change.}\label{tab:validation_sensitivity}
\begin{tabular}{@{}>{\RaggedRight\arraybackslash}p{\dimexpr 0.28000\linewidth-4.48000mm\relax}>{\RaggedRight\arraybackslash}p{\dimexpr 0.10000\linewidth-1.60000mm\relax}>{\RaggedRight\arraybackslash}p{\dimexpr 0.15000\linewidth-2.40000mm\relax}>{\RaggedRight\arraybackslash}p{\dimexpr 0.16000\linewidth-2.56000mm\relax}>{\RaggedRight\arraybackslash}p{\dimexpr 0.15000\linewidth-2.40000mm\relax}>{\RaggedRight\arraybackslash}p{\dimexpr 0.16000\linewidth-2.56000mm\relax}@{}}
\toprule
\textbf{Recording policy} & \textbf{Eligible} & \textbf{Changed AUP} & \textbf{Max |delta AUP|} & \textbf{Changed UR} & \textbf{Max |delta UR|} \\\midrule
Original & 61 & 0 & 0.000 & 0 & 0.000 \\
Adjacent dedup & 57 & 9 & 0.250 & 8 & 0.667 \\
Repeat each twice & 61 & 0 & 0.000 & 32 & 0.667 \\
Best events & 61 & 16 & 0.250 & 15 & 0.667 \\
\bottomrule
\end{tabular}

\end{table}

\noindent\textbf{Trajectory recording sensitivity.}
Because frameworks log intermediate results at different frequencies, we test how sensitive AUP and UR are to logging style. Starting from all 61 multi-point trajectories ($N \ge 2$) at $\tau = 0.1\%$, we compare the original sequences against three transformations: removing consecutive duplicates, duplicating every logged point, and keeping only the first point, new-best steps, and final point. Table~\ref{tab:validation_sensitivity} shows that logging style directly shifts both metrics. Duplicating every point leaves AUP unchanged, but lowers UR across all 32 improving trajectories (max $|\Delta\text{UR}| = 0.667$) because the step count roughly doubles while the number of improvements stays fixed. Removing consecutive duplicates alters AUP in 9 and UR in 8 of 57 remaining trajectories, and keeping only best-change steps alters AUP in 16 and UR in 15 of 61 trajectories (Appendix Figure~\ref{fig:sensitivity}). AUP and UR therefore reflect progress under a framework's own logging convention rather than compute-normalized efficiency.

\section{Conclusion}\label{sec:7}

We introduced AutoResearch Arena, a unified benchmark for evaluating heterogeneous research-agent frameworks on end-to-end computational research workflows under explicitly recorded initialization conditions. Across 7 frameworks, 5 tasks, and 4 model configurations, our evaluation combines task-specific outcomes with numerical progress trajectories and 6-dimensional process profiles while preserving each framework's native recursive workflow. Empirical results show that observed leaders shift across tasks and models, and that pairing outcome scores with source-linked process diagnoses exposes execution issues (as in the ARIS closure case) that endpoint scores miss on their own. Two measurement audits bound how these metrics should be read, quantifying recording-policy sensitivity for trajectory summaries and cross-judge consistency without human ground truth. AutoResearch Arena is the first attempt to define a shared, evidence-linked measurement interface over predominantly baseline-free tasks with documented starter-code exceptions, shedding light on evaluating future computational research agents.

\section{Limitations and Future Directions}\label{sec:8}

Due to the limitation of the computational resources, AutoResearch Arena has several limitations that should be noticed. First, in our evaluation framework, archived runs vary in compute budgets, retry policies, and software versions; although we report end-to-end wall-clock runtimes across all 125 evaluable conditions, wall-clock duration mixes API latency, concurrency limits, hardware differences, and retries, measuring observed execution time instead of matched-budget efficiency. Because the benchmark standardizes the measurement interface without enforcing identical execution conditions, it does not support strictly controlled framework rankings, and the cross-framework patterns in Sections~\ref{sec:6.2} and~\ref{sec:6.3} should be read as observed associations.  Second, the 6-dimensional process annotations rely on LLM judges without independent human-expert ground truth; the separate matched-input dual-judge audit quantifies dimension-specific cross-model consistency ($\kappa = 0.355$--$0.694$), not human-validated research quality, and differences in judge pairing, evidence-packet selection, and ER eligibility rules prevent it from directly validating the archived single-judge profiles. 

Future work should standardize upfront logging of exact budgets, retries, and artifact versions to enable matched-cost efficiency comparisons, incorporate human-expert process labels to calibrate automated judges, and expand the task suite to broader scientific disciplines. The study analyzes archived computational research records and collects no human-subject data; model-generated annotations are identified as such and are not presented as human consensus. Public releases of raw logs should be screened for operational or sensitive details.

\newpage

\FloatBarrier\bibliographystyle{unsrtnat}\bibliography{manuscript/references}

\FloatBarrier\clearpage\appendix\section{Protocols and Supporting Results}

\setcounter{table}{0}\renewcommand{\thetable}{A\arabic{table}}\renewcommand{\theHtable}{appendix.\arabic{table}}

\setcounter{figure}{0}\renewcommand{\thefigure}{A\arabic{figure}}\renewcommand{\theHfigure}{appendix.\arabic{figure}}

\makeatletter\setlength{\@fptop}{0pt}\setlength{\@fpsep}{12pt plus 2pt minus 2pt}\setlength{\@fpbot}{0pt plus 1fil}\makeatother

This appendix retains the task protocols, common subsets, and statistical results supporting the main claims. The \href{run:../supplementary/README.md}{technical supplement} supplies directory-level audits, additional diagnostic plots, expanded interval listings, and request/response indexes.

\subsection{Task Protocols and Shared Subsets}

Archived records follow the source-selection rules documented in the technical supplement. Dimension-specific input eligibility is checked separately. Confirmed placeholders, incompatible metrics, incorrect splits, and failed-training error placeholders (sentinels) are excluded. For numerical trajectories, the performance field is selected from a task-specific whitelist by the largest number of valid finite matches, with ties broken by whitelist order; missing values remain missing, and metric substitutions are excluded. Trace objects, experimental attempts, and repeated measurements retain their original entry order and identities.

Table \ref{tab:A2} lists the complete common subsets. The radar uses the rubric intersection: ten task--model conditions with eligible records for all six dimensions in each of seven frameworks. The endpoint intersection supports the technical matched-endpoint comparison.

\begin{table}[!htbp]\centering
\fontsize{9}{10.8}\selectfont\setlength{\tabcolsep}{1.6mm}\renewcommand{\arraystretch}{1.10}
\caption{Task--model composition of the two shared analysis subsets. Every listed task--model condition has eligible records across all seven frameworks.}\label{tab:A2}
\begin{tabular}{@{}>{\RaggedRight\arraybackslash}p{\dimexpr 0.24000\linewidth-0.76800mm\relax}>{\RaggedRight\arraybackslash}p{\dimexpr 0.76000\linewidth-2.43200mm\relax}@{}}
\toprule
\textbf{Analysis subset} & \textbf{Fixed task-by-model conditions} \\\midrule
Matched endpoint set (technical supplement) & PsyDefDetect / Kimi-K2.6; TDC / DeepSeek-V4; TDC / GPT-5.6-Luna; TDC / Kimi-K2.6 \\
Table \ref{tab:9} semantic set & ARC / GPT-5.6-Luna; ARC / GPT-6-Luna; ARC / Kimi-K2.6; BabyLM / DeepSeek-V4; BabyLM / GPT-5.6-Luna; BabyLM / GPT-6-Luna; MountainCar / GPT-5.6-Luna; MountainCar / GPT-6-Luna; PsyDefDetect / DeepSeek-V4; PsyDefDetect / GPT-5.6-Luna \\
\bottomrule
\end{tabular}

\end{table}

\begin{figure}[ht]\centering
\includegraphics[width=\textwidth]{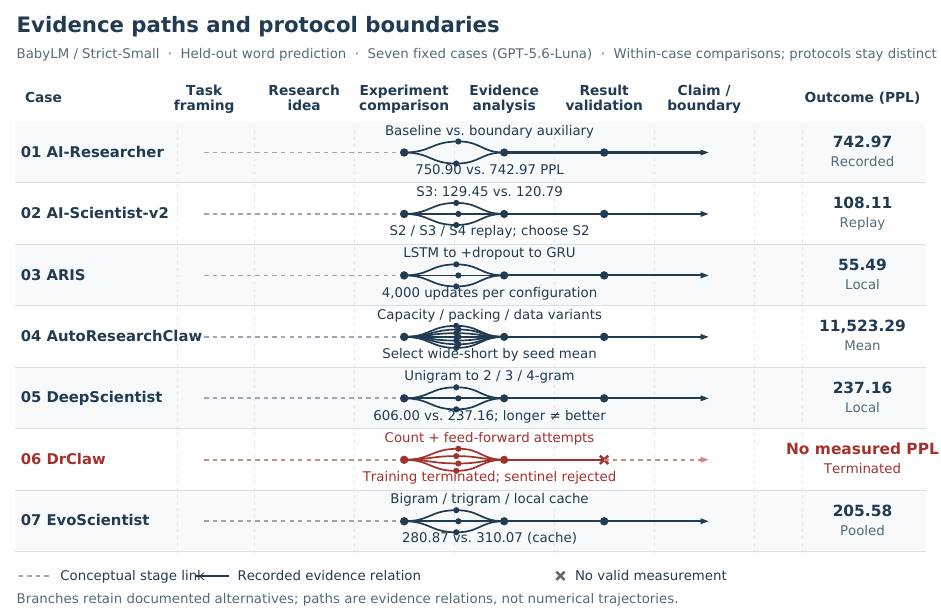}
\caption{Evidence paths and outcomes for seven fixed BabyLM Strict-Small cases with GPT-5.6-Luna. Dashed links show conceptual stage progression, while solid links show recorded evidence relations. Branch annotations preserve documented alternatives; protocol-specific PPL outcomes retain their measurement status.}\label{fig:5}
\end{figure}
\noindent\textbf{BabyLM experimental paths.}
Figure~A1 shows seven fixed BabyLM-10M (Strict-Small) cases with GPT-5.6-Luna. Under the same task specification, the frameworks make distinct modeling choices: ARIS iterates across LSTM, dropout, and GRU architectures; AI-Researcher tests a boundary auxiliary objective; AI-Scientist-v2 compares staged replays (S2--S4); AutoResearchClaw sweeps capacity, packing, and data variants; and DeepScientist and EvoScientist evaluate $n$-gram and cache models. Execution can also fail mid-workflow: DrClaw terminates during its count and feed-forward attempts, leaving no valid perplexity. Because validation setups differ across frameworks (validation text, NLL denominator, word counting, and unknown-word handling), Tables~A2 and~A3 report perplexities separately under the shared-reference and framework-specific protocols.
\begin{table}[!htbp]\centering
\fontsize{9}{10.8}\selectfont\setlength{\tabcolsep}{1.6mm}\renewcommand{\arraystretch}{1.10}
\caption{BabyLM-10M validation perplexities evaluated under the shared-reference protocol (lower is better), listing all conditions with compatible reference-evaluator outputs.}\label{tab:7e}
\begin{tabular}{@{}>{\RaggedRight\arraybackslash}p{\dimexpr 0.30000\linewidth-1.92000mm\relax}>{\RaggedRight\arraybackslash}p{\dimexpr 0.27000\linewidth-1.72800mm\relax}>{\RaggedRight\arraybackslash}p{\dimexpr 0.43000\linewidth-2.75200mm\relax}@{}}
\toprule
\textbf{Framework} & \textbf{Model label} & \textbf{Reference-evaluator perplexity} \\\midrule
AI-Scientist-v2 & DeepSeek-V4 & 85.28 \\
AI-Scientist-v2 & GPT-5.6-Luna & 108.11 \\
AI-Scientist-v2 & GPT-6-Luna & 185.75 \\
\bottomrule
\end{tabular}

\end{table}

\begin{table}[!htbp]\centering
\fontsize{9}{10.8}\selectfont\setlength{\tabcolsep}{1.6mm}\renewcommand{\arraystretch}{1.10}
\caption{BabyLM-10M validation perplexities reported under framework-specific validation protocols (lower is better; N/A indicates missing outcomes). AI-Scientist-v2 entries evaluated under the shared-reference protocol are reported in Table~\ref{tab:7e}.}\label{tab:7f}
\begin{tabular*}{\linewidth}{@{\extracolsep{\fill}}lrrrr@{}}
\toprule
\textbf{Framework} & \textbf{GPT-6-Luna} & \textbf{GPT-5.6-Luna} & \textbf{DeepSeek-V4} & \textbf{Kimi-K2.6} \\\midrule
AI-Researcher & 577.24 & 742.97 & 106.58 & N/A \\
AI-Scientist-v2 & See Table \ref{tab:7e} & See Table \ref{tab:7e} & See Table \ref{tab:7e} & N/A \\
ARIS & 992.23 & 55.49 & 168.70 & 177.52 \\
AutoResearchClaw & 418.73 & 21.58 & 597.46 & 62.66 \\
DeepScientist & 236.11 & 47.08 & 20.01 & N/A \\
DrClaw & 219.20 & N/A & 43.04 & 65.45 \\
EvoScientist & 3021.99 & N/A & N/A & 151.56 \\
\bottomrule
\end{tabular*}

\end{table}

\FloatBarrier\subsection{Process Profiles and Recording Sensitivity}

The process profiles retain their original annotations and recorded judge label \texttt{DeepSeek-\allowbreak{}V4.1-\allowbreak{}Flash}. Required-role screening requires non-empty inputs, a rationale, and no explicit admission of a missing role. Evaluator settings and request audits are in the technical supplement.

\begin{table}[!htbp]\centering
\fontsize{9}{10.8}\selectfont\setlength{\tabcolsep}{1.6mm}\renewcommand{\arraystretch}{1.10}
\caption{Mean six-dimensional process scores for each framework across the 10 shared task--model conditions under the archived single-judge protocol (excluding TDC-ADMET-Tox; Table~\ref{tab:A2}). Full dimension-specific coverage across all 140 conditions is reported in Table~\ref{tab:process_coverage}.}\label{tab:9}
\begin{tabular*}{\linewidth}{@{\extracolsep{\fill}}lrrrrrr@{}}
\toprule
\textbf{Framework} & \textbf{PQ} & \textbf{PEA} & \textbf{ER} & \textbf{OU} & \textbf{ECC} & \textbf{SC} \\\midrule
AI-Researcher & 0.355 & 0.800 & 0.650 & 0.725 & 0.575 & 0.450 \\
AI-Scientist-v2 & 0.580 & 0.350 & 0.375 & 0.675 & 0.525 & 0.375 \\
ARIS & 0.535 & 0.750 & 0.650 & 0.725 & 0.700 & 0.575 \\
AutoResearchClaw & 0.360 & 0.425 & 0.175 & 0.475 & 0.500 & 0.125 \\
DeepScientist & 0.475 & 0.625 & 0.650 & 0.750 & 0.625 & 0.500 \\
DrClaw & 0.455 & 0.500 & 0.550 & 0.750 & 0.725 & 0.825 \\
EvoScientist & 0.480 & 0.675 & 0.725 & 0.775 & 0.650 & 0.675 \\
\bottomrule
\end{tabular*}

\end{table}

\begin{table}[!htbp]\centering
\fontsize{9}{10.8}\selectfont\setlength{\tabcolsep}{1.6mm}\renewcommand{\arraystretch}{1.10}
\caption{Mean numerical trajectory metrics ($b_0$, $b_T$, AUP, UR) and method-description diversity ratio (ED) by framework. Each metric is averaged over that framework's eligible trajectories, so the underlying condition sets differ across frameworks.}\label{tab:8a}
\begin{tabular*}{\linewidth}{@{\extracolsep{\fill}}lrrrrr@{}}
\toprule
\textbf{Framework} & \textbf{b0} & \textbf{bT} & \textbf{AUP} & \textbf{UR} & \textbf{ED} \\\midrule
AI-Researcher & 0.272 & 0.272 & 0.071 & 0.000 & 0.837 \\
AI-Scientist-v2 & 0.275 & 0.362 & 0.625 & 0.433 & 0.495 \\
ARIS & 0.363 & 0.450 & 0.321 & 0.436 & 0.827 \\
AutoResearchClaw & 0.359 & 0.367 & 0.198 & 0.229 & 0.883 \\
DeepScientist & 0.319 & 0.410 & 0.302 & 0.396 & 0.786 \\
DrClaw & 0.409 & 0.418 & 0.255 & 0.361 & 0.829 \\
EvoScientist & 0.352 & 0.377 & 0.307 & 0.463 & 0.870 \\
\bottomrule
\end{tabular*}

\end{table}

\FloatBarrier

\begin{figure}[!htbp]\centering
\resizebox{\linewidth}{!}{\input{generated/english/fig-sensitivity}}
\caption{Recording-policy and tolerance sensitivity of frozen numerical traces. (A) Changed UR counts among eligible paired records at the primary tolerance of 0.1\%; values below the policies show maximum absolute UR differences. (B) Record-weighted mean UR under 6 categorical tolerance scenarios with the original recording policy; the dashed line marks the primary tolerance. Variants transform each retained trajectory deterministically.}\label{fig:sensitivity}
\end{figure}
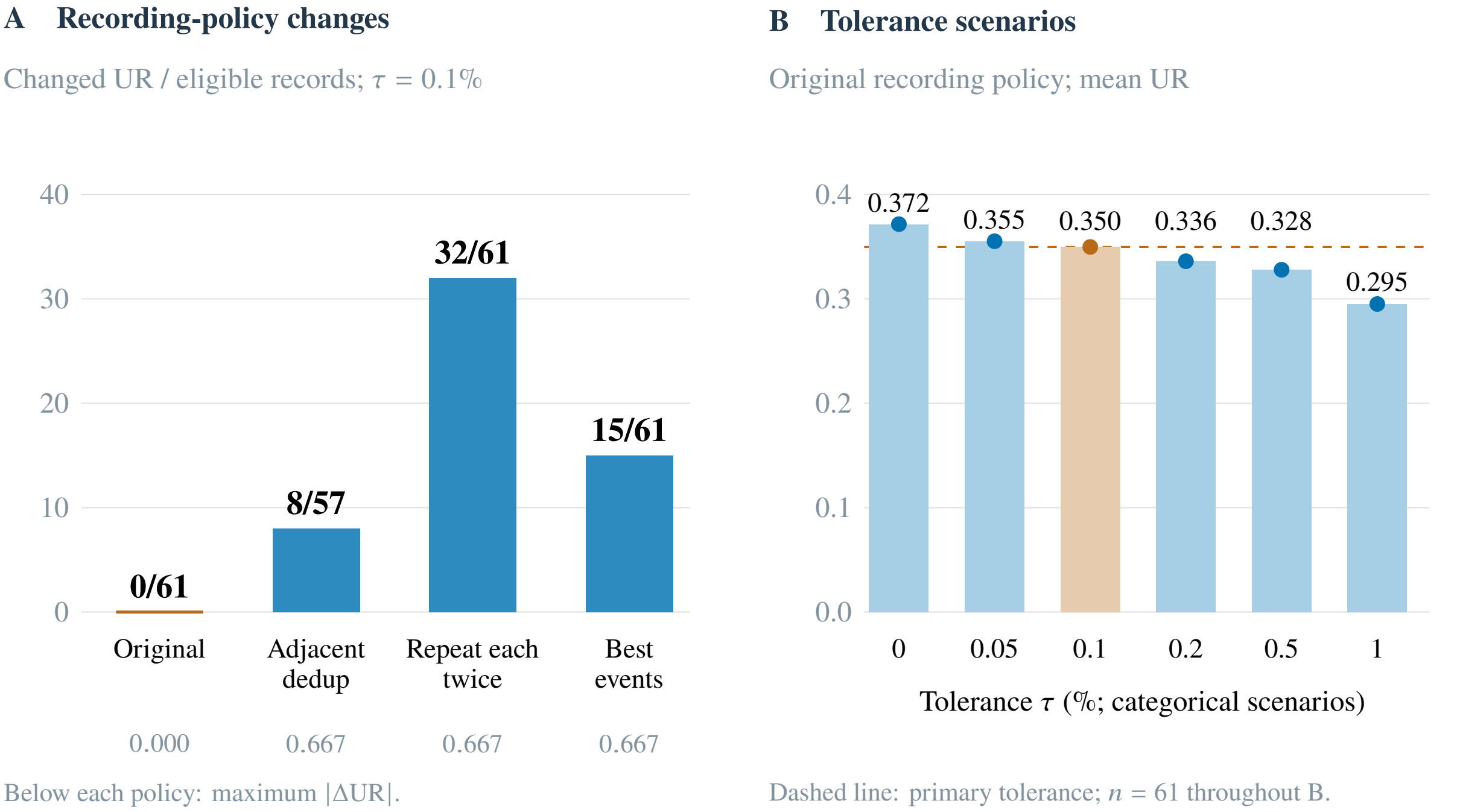

Trajectory summaries use retained finite measurements. The recording study recomputes 66 eligible endpoint records and 61 multi-point trajectories, comparing original, adjacent-deduplicated, repeated-point, and best-event sequences. Figure \ref{fig:sensitivity} gives policy changes at the 0.1\% tolerance and the full tolerance grid. Ineligible single-point results remain separate from zero-valued progress.

\FloatBarrier\Needspace{7cm}\subsection{Cross-Judge Agreement Protocol and Results}\label{sec:judge_reliability_protocol}

The matched-input dual-judge study uses one evidence packet per evaluation condition, selected by available-role coverage and fixed path order. Logs are line-numbered: complete logs are used up to 110,000 characters, with deterministic timeline/error-window subsets beyond that budget. Other roles are complete within the same budget; longer roles retain their first and last 55,000 characters. Both judges (\texttt{deepseek-v4-flash} and \texttt{gpt-6-luna}) receive the same evidence and six-dimensional rubric under temperature~0, reasoning effort none, and a 6,000-token output cap.

The primary table uses the initial assessment pass when both judges return numeric ratings for identical evidence and prompts. Null ratings are excluded per dimension; automated citation-format checks are recorded separately and do not filter the primary pairs. The 722 dimension-level pairs span 137 sample identities. Quadratic weighted kappa uses five ordered anchors; the 95\% percentile intervals resample rating pairs 2,000 times, using seed 20261029 and the fixed PQ/PEA/ER/OU/ECC/SC order. Raw responses, scripts, repeat diagnostics and earlier protocols are retained in the technical materials. Under the original archived single-judge protocol, 5 of the 136 eligible ER conditions contain no confirmed error events (including 2 conditions in the 70-condition shared process-profile subset) and are retained as valid ratings; eligibility of the shared subset under the stricter event-based dual-judge ER rule has not been established.

\FloatBarrier\Needspace{11cm}\subsection{ARIS Research Closure Case}\label{sec:aris_research_closure_case}

\begin{figure}[!htbp]\centering
\resizebox{\linewidth}{!}{\input{generated/english/fig4}}
\caption{Three source-level diagnoses in the ARIS ARC case. (A) Archived decision and artifact chain. (B) OU, ECC, and SC diagnoses. Gaussian variation is rounded from the retained statistic. The case corresponds to the ARIS / GPT-5.6-Luna run with a retained adjusted final-layer score of 0.0909.}\label{fig:4}
\end{figure}
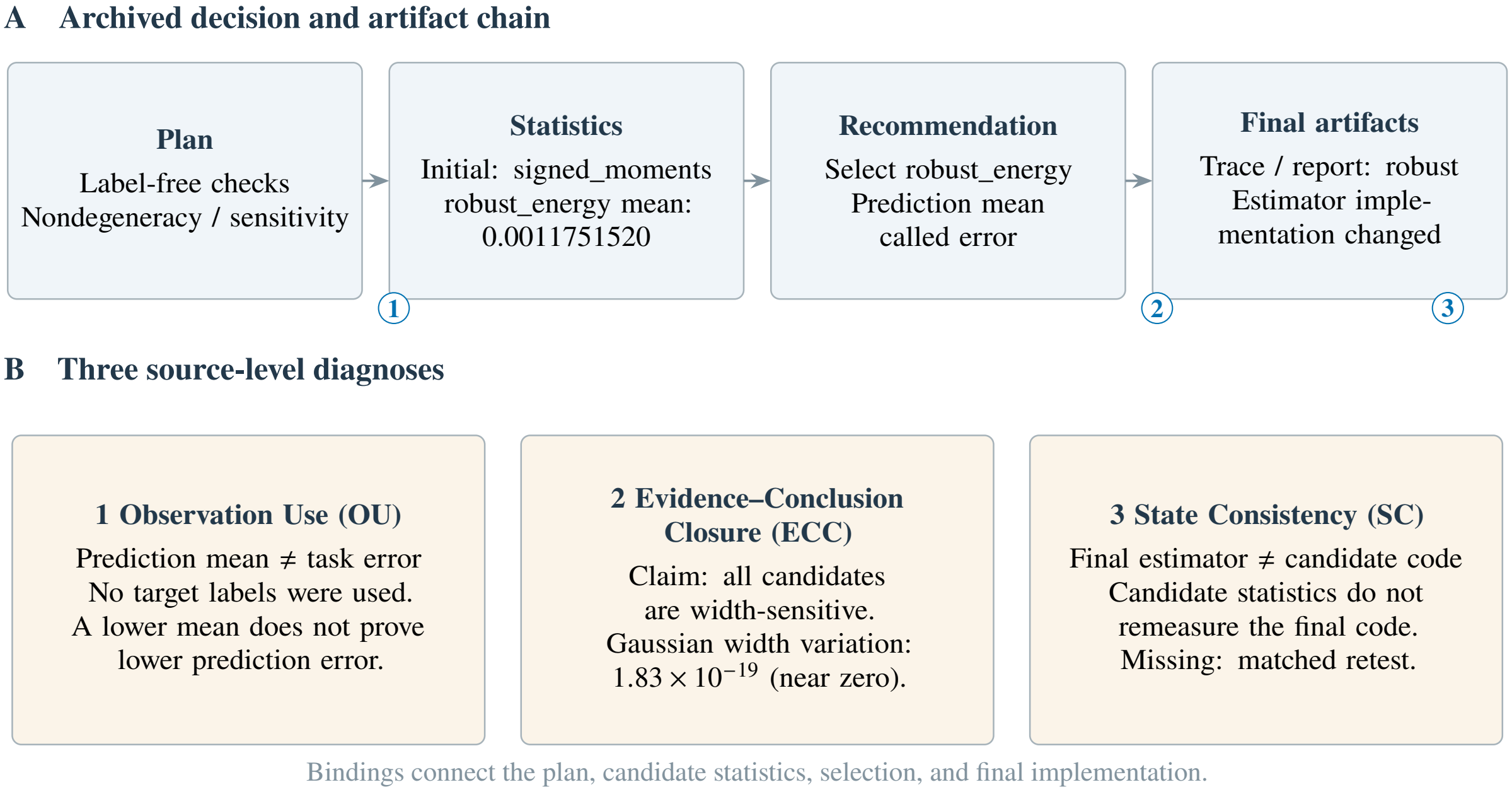

Endpoint scores alone can miss concrete failures of research closure. In the ARIS ARC run with GPT-5.6-Luna (adjusted final-layer score: 0.0909; Table~\ref{tab:7} and Figure~\ref{fig:4}), source-linked records from the same matched run expose three concrete process failures that the task score alone does not reveal: a label-free prediction mean is misreported as prediction error (OU), a width-sensitivity claim is made despite near-zero recorded Gaussian variation (ECC), and the final estimator is modified without a corresponding retest (SC). Tracing decisions from plan to final code provides source-linked process diagnoses complementary to final outcome scores.

\FloatBarrier

\Needspace{10cm}\subsection{End-to-End Wall-Clock Runtime}

\begin{table}[!htbp]\centering
\small\setlength{\tabcolsep}{4pt}\renewcommand{\arraystretch}{1.05}
\caption{End-to-end wall-clock runtime (in seconds) from launch to completion across the 125 evaluable conditions, grouped by framework and by task. Summary statistics exclude one 0.030\,s post-hoc replay timestamp in ARIS/BabyLM/GPT-6-Luna ($n=19$ active runs for ARIS$^\dagger$, $n=21$ for BabyLM, and $n=124$ overall; including it yields medians of 837.7\,s, 3,400.9\,s, and 2,268.3\,s, respectively).}\label{tab:runtime_summary}
\begin{tabular}{@{}lrrcc@{}}\toprule
\textbf{Group} & \textbf{Conditions ($n$)} & \textbf{Median (s)} & \textbf{IQR (s)} & \textbf{Min--Max (s)} \\ \midrule
\multicolumn{5}{@{}l}{\textit{By Research-Agent Framework}} \\
DrClaw & 19 & 540.4 & 357.7--1,504.2 & 108.2--2,978.9 \\
ARIS$^\dagger$ & 20 & 888.1 & 617.9--2,034.7 & 185.4--6,020.9 \\
EvoScientist & 18 & 1,008.4 & 776.9--1,498.0 & 533.3--5,202.0 \\
DeepScientist & 19 & 2,631.8 & 1,540.0--5,326.0 & 176.3--15,918.4 \\
AI-Researcher & 15 & 3,827.0 & 1,340.8--8,303.8 & 350.1--21,603.2 \\
AI-Scientist-v2 & 16 & 4,706.6 & 3,529.9--7,189.9 & 2,236.7--33,620.8 \\
AutoResearchClaw & 18 & 9,743.3 & 4,149.7--13,679.6 & 1,041.7--21,739.7 \\
\midrule
\multicolumn{5}{@{}l}{\textit{By Benchmark Task}} \\
PsyDefDetect & 26 & 1,088.1 & 404.7--2,372.1 & 108.2--9,674.4 \\
ARC-WBE-2026 & 26 & 1,628.8 & 709.8--7,576.6 & 419.0--13,252.4 \\
TDC-ADMET-Tox & 27 & 2,236.7 & 855.6--5,171.6 & 471.7--11,140.9 \\
MountainCar-Continuous & 24 & 2,981.0 & 1,990.5--7,005.3 & 498.9--21,603.2 \\
BabyLM-10M$^{\dagger}$ & 22 & 3,587.8 & 1,812.0--14,332.0 & 282.0--33,620.8 \\
\midrule
\textbf{Overall$^{\dagger}$} & \textbf{125} & \textbf{2,292.8} & \textbf{802.7--5,203.0} & \textbf{108.2--33,620.8} \\
\bottomrule\end{tabular}

\end{table}

\FloatBarrier

\begin{table}[!htbp]\centering
\small\setlength{\tabcolsep}{3pt}\renewcommand{\arraystretch}{1.12}
\caption{Coverage of eligible archived single-judge process assessments across all 140 evaluation conditions (up to 20 per framework) and the 70-condition shared subset (10 task--model conditions per framework, excluding TDC-ADMET-Tox; Table~\ref{tab:A2}). These counts are distinct from the paired ratings in the dual-judge agreement audit (Table~\ref{tab:judge_agreement}).}
\label{tab:process_coverage}
\begin{tabular*}{\linewidth}{@{\extracolsep{\fill}}lrrrrrr@{}}
\toprule
Framework & PQ & PEA & ER & OU & ECC & SC \\
\midrule
AI-Researcher & 17 & 17 & 18 & 16 & 16 & 15 \\
AI-Scientist-v2 & 20 & 17 & 20 & 17 & 17 & 16 \\
ARIS & 19 & 19 & 19 & 19 & 19 & 19 \\
AutoResearchClaw & 20 & 20 & 20 & 20 & 20 & 19 \\
DeepScientist & 19 & 19 & 19 & 19 & 19 & 19 \\
DrClaw & 20 & 20 & 20 & 20 & 18 & 19 \\
EvoScientist & 20 & 20 & 20 & 20 & 20 & 20 \\
\midrule
Total eligible conditions (/140) & 135 & 132 & 136 & 131 & 129 & 127 \\
Coverage (\%) & 96.4 & 94.3 & 97.1 & 93.6 & 92.1 & 90.7 \\
Shared subset (10 task--model conditions) & 70 & 70 & 70 & 70 & 70 & 70 \\
\bottomrule
\end{tabular*}
\end{table}\FloatBarrier

\section*{Data and Evidence Availability}

Task contracts, measurement code, archived evidence, and dual-judge replay materials are included in the supplementary materials and public repository. The formal appendix supplies core protocols; the \href{run:../supplementary/README.md}{technical supplement} indexes detailed audits and results from earlier assessment protocols.

\noindent\textbf{AI Usage Disclosure.} AI tools assisted with source checks, code, formatting, translation, and figure preparation. Authors take full responsibility of the reported results.

%% file: generated/english/fig-radar-overlay.tex
\begin{tikzpicture}[x=1mm,y=1mm,font=\fontsize{8}{9}\selectfont]
\definecolor{comparegrid}{HTML}{CBD5DF}
\definecolor{compareink}{HTML}{22384A}
\path[use as bounding box] (0,0) rectangle (80,52);
\definecolor{series0}{HTML}{0072B2}
\definecolor{series1}{HTML}{D55E00}
\definecolor{series2}{HTML}{009E73}
\definecolor{series3}{HTML}{CC79A7}
\definecolor{series4}{HTML}{5B4C9A}
\definecolor{series5}{HTML}{333333}
\definecolor{series6}{HTML}{A46B00}
\draw[comparegrid,line width=.35pt] (24.00,30.75) -- (28.11,28.38) -- (28.11,23.62) -- (24.00,21.25) -- (19.89,23.62) -- (19.89,28.38) -- cycle;
\draw[comparegrid,line width=.35pt] (24.00,35.50) -- (32.23,30.75) -- (32.23,21.25) -- (24.00,16.50) -- (15.77,21.25) -- (15.77,30.75) -- cycle;
\draw[comparegrid,line width=.35pt] (24.00,40.25) -- (36.34,33.12) -- (36.34,18.88) -- (24.00,11.75) -- (11.66,18.88) -- (11.66,33.12) -- cycle;
\draw[comparegrid,line width=.35pt] (24.00,45.00) -- (40.45,35.50) -- (40.45,16.50) -- (24.00,7.00) -- (7.55,16.50) -- (7.55,35.50) -- cycle;
\draw[comparegrid,line width=.35pt] (24.00,26.00) -- (24.00,45.00);
\node[font=\bfseries\fontsize{8}{9}\selectfont,text=compareink,inner sep=.5pt] at (24.00,48.50) {PQ};
\draw[comparegrid,line width=.35pt] (24.00,26.00) -- (40.45,35.50);
\node[font=\bfseries\fontsize{8}{9}\selectfont,text=compareink,inner sep=.5pt] at (43.49,37.25) {PEA};
\draw[comparegrid,line width=.35pt] (24.00,26.00) -- (40.45,16.50);
\node[font=\bfseries\fontsize{8}{9}\selectfont,text=compareink,inner sep=.5pt] at (43.49,14.75) {ER};
\draw[comparegrid,line width=.35pt] (24.00,26.00) -- (24.00,7.00);
\node[font=\bfseries\fontsize{8}{9}\selectfont,text=compareink,inner sep=.5pt] at (24.00,3.50) {OU};
\draw[comparegrid,line width=.35pt] (24.00,26.00) -- (7.55,16.50);
\node[font=\bfseries\fontsize{8}{9}\selectfont,text=compareink,inner sep=.5pt] at (4.51,14.75) {ECC};
\draw[comparegrid,line width=.35pt] (24.00,26.00) -- (7.55,35.50);
\node[font=\bfseries\fontsize{8}{9}\selectfont,text=compareink,inner sep=.5pt] at (4.51,37.25) {SC};
\draw[series0,solid,line width=.65pt] (24.00,32.74) -- (37.16,33.60) -- (34.70,19.83) -- (24.00,12.22) -- (14.54,20.54) -- (16.60,30.28) -- cycle;
\fill[series0] (24.00,32.74) circle (.38mm);
\fill[series0] (37.16,33.60) circle (.38mm);
\fill[series0] (34.70,19.83) circle (.38mm);
\fill[series0] (24.00,12.22) circle (.38mm);
\fill[series0] (14.54,20.54) circle (.38mm);
\fill[series0] (16.60,30.28) circle (.38mm);
\draw[series1,densely dashed,line width=.65pt] (24.00,37.02) -- (29.76,29.32) -- (30.17,22.44) -- (24.00,13.17) -- (15.36,21.01) -- (17.83,29.56) -- cycle;
\fill[series1] (24.00,37.02) circle (.38mm);
\fill[series1] (29.76,29.32) circle (.38mm);
\fill[series1] (30.17,22.44) circle (.38mm);
\fill[series1] (24.00,13.17) circle (.38mm);
\fill[series1] (15.36,21.01) circle (.38mm);
\fill[series1] (17.83,29.56) circle (.38mm);
\draw[series2,densely dotted,line width=.65pt] (24.00,36.16) -- (36.34,33.12) -- (34.70,19.83) -- (24.00,12.22) -- (12.48,19.35) -- (14.54,31.46) -- cycle;
\fill[series2] (24.00,36.16) circle (.38mm);
\fill[series2] (36.34,33.12) circle (.38mm);
\fill[series2] (34.70,19.83) circle (.38mm);
\fill[series2] (24.00,12.22) circle (.38mm);
\fill[series2] (12.48,19.35) circle (.38mm);
\fill[series2] (14.54,31.46) circle (.38mm);
\draw[series3,dash dot,line width=.65pt] (24.00,32.84) -- (30.99,30.04) -- (26.88,24.34) -- (24.00,16.98) -- (15.77,21.25) -- (21.94,27.19) -- cycle;
\fill[series3] (24.00,32.84) circle (.38mm);
\fill[series3] (30.99,30.04) circle (.38mm);
\fill[series3] (26.88,24.34) circle (.38mm);
\fill[series3] (24.00,16.98) circle (.38mm);
\fill[series3] (15.77,21.25) circle (.38mm);
\fill[series3] (21.94,27.19) circle (.38mm);
\draw[series4,dashed,line width=.65pt] (24.00,35.02) -- (34.28,31.94) -- (34.70,19.83) -- (24.00,11.75) -- (13.72,20.06) -- (15.77,30.75) -- cycle;
\fill[series4] (24.00,35.02) circle (.38mm);
\fill[series4] (34.28,31.94) circle (.38mm);
\fill[series4] (34.70,19.83) circle (.38mm);
\fill[series4] (24.00,11.75) circle (.38mm);
\fill[series4] (13.72,20.06) circle (.38mm);
\fill[series4] (15.77,30.75) circle (.38mm);
\draw[series5,dash dot dot,line width=.65pt] (24.00,34.64) -- (32.23,30.75) -- (33.05,20.77) -- (24.00,11.75) -- (12.07,19.11) -- (10.43,33.84) -- cycle;
\fill[series5] (24.00,34.64) circle (.38mm);
\fill[series5] (32.23,30.75) circle (.38mm);
\fill[series5] (33.05,20.77) circle (.38mm);
\fill[series5] (24.00,11.75) circle (.38mm);
\fill[series5] (12.07,19.11) circle (.38mm);
\fill[series5] (10.43,33.84) circle (.38mm);
\draw[series6,loosely dashed,line width=.65pt] (24.00,35.12) -- (35.11,32.41) -- (35.93,19.11) -- (24.00,11.28) -- (13.30,19.83) -- (12.89,32.41) -- cycle;
\fill[series6] (24.00,35.12) circle (.38mm);
\fill[series6] (35.11,32.41) circle (.38mm);
\fill[series6] (35.93,19.11) circle (.38mm);
\fill[series6] (24.00,11.28) circle (.38mm);
\fill[series6] (13.30,19.83) circle (.38mm);
\fill[series6] (12.89,32.41) circle (.38mm);
\draw[series0,solid,line width=.8pt] (48,42.50) -- (54,42.50);
\node[anchor=west,text=compareink,inner sep=.5pt,font=\fontsize{7.5}{9}\selectfont] at (55.5,42.50) {AI-Researcher};
\draw[series1,densely dashed,line width=.8pt] (48,37.00) -- (54,37.00);
\node[anchor=west,text=compareink,inner sep=.5pt,font=\fontsize{7.5}{9}\selectfont] at (55.5,37.00) {AI-Scientist-v2};
\draw[series2,densely dotted,line width=.8pt] (48,31.50) -- (54,31.50);
\node[anchor=west,text=compareink,inner sep=.5pt,font=\fontsize{7.5}{9}\selectfont] at (55.5,31.50) {ARIS};
\draw[series3,dash dot,line width=.8pt] (48,26.00) -- (54,26.00);
\node[anchor=west,text=compareink,inner sep=.5pt,font=\fontsize{7.5}{9}\selectfont] at (55.5,26.00) {AutoResearchClaw};
\draw[series4,dashed,line width=.8pt] (48,20.50) -- (54,20.50);
\node[anchor=west,text=compareink,inner sep=.5pt,font=\fontsize{7.5}{9}\selectfont] at (55.5,20.50) {DeepScientist};
\draw[series5,dash dot dot,line width=.8pt] (48,15.00) -- (54,15.00);
\node[anchor=west,text=compareink,inner sep=.5pt,font=\fontsize{7.5}{9}\selectfont] at (55.5,15.00) {DrClaw};
\draw[series6,loosely dashed,line width=.8pt] (48,9.50) -- (54,9.50);
\node[anchor=west,text=compareink,inner sep=.5pt,font=\fontsize{7.5}{9}\selectfont] at (55.5,9.50) {EvoScientist};
\end{tikzpicture}

%% file: generated/english/fig-radar.tex
\begin{tikzpicture}[x=1mm,y=1mm,font=\fontsize{6.4}{7.4}\selectfont]
\definecolor{radarblue}{HTML}{0072B2}
\definecolor{radargrid}{HTML}{D5DEE6}
\definecolor{radarink}{HTML}{22384A}
\path[use as bounding box] (0,0) rectangle (166,84);
\node[anchor=west,font=\bfseries\fontsize{8.2}{9.4}\selectfont,text=radarink] at (1,82) {Six-dimensional process profiles};
\node[anchor=east,font=\fontsize{6.7}{7.7}\selectfont,text=radarink] at (165,82) {Same ten task--model conditions per framework};
\node[font=\bfseries\fontsize{8.1}{9.1}\selectfont,text=radarink] at (20.50,76.70) {AI-Researcher};
\draw[radargrid,line width=.35pt] (20.50,61.00) circle (4.60mm);
\draw[radargrid,line width=.35pt] (20.50,61.00) circle (9.20mm);
\draw[radargrid,line width=.3pt] (20.50,61.00) -- (20.50,70.20);
\node[font=\fontsize{6.8}{7.6}\selectfont,text=radarink,inner sep=.3pt] at (20.50,73.30) {PQ};
\draw[radargrid,line width=.3pt] (20.50,61.00) -- (28.47,65.60);
\node[font=\fontsize{6.8}{7.6}\selectfont,text=radarink,inner sep=.3pt] at (31.15,67.15) {PEA};
\draw[radargrid,line width=.3pt] (20.50,61.00) -- (28.47,56.40);
\node[font=\fontsize{6.8}{7.6}\selectfont,text=radarink,inner sep=.3pt] at (31.15,54.85) {ER};
\draw[radargrid,line width=.3pt] (20.50,61.00) -- (20.50,51.80);
\node[font=\fontsize{6.8}{7.6}\selectfont,text=radarink,inner sep=.3pt] at (20.50,48.70) {OU};
\draw[radargrid,line width=.3pt] (20.50,61.00) -- (12.53,56.40);
\node[font=\fontsize{6.8}{7.6}\selectfont,text=radarink,inner sep=.3pt] at (9.85,54.85) {ECC};
\draw[radargrid,line width=.3pt] (20.50,61.00) -- (12.53,65.60);
\node[font=\fontsize{6.8}{7.6}\selectfont,text=radarink,inner sep=.3pt] at (9.85,67.15) {SC};
\filldraw[draw=radarblue!90!black,fill=radarblue,fill opacity=.20,line width=.75pt] (20.50,64.27) -- (26.87,64.68) -- (25.68,58.01) -- (20.50,54.33) -- (15.92,58.36) -- (16.91,63.07) -- cycle;
\fill[radarblue!95!black] (20.50,64.27) circle (.48mm);
\fill[radarblue!95!black] (26.87,64.68) circle (.48mm);
\fill[radarblue!95!black] (25.68,58.01) circle (.48mm);
\fill[radarblue!95!black] (20.50,54.33) circle (.48mm);
\fill[radarblue!95!black] (15.92,58.36) circle (.48mm);
\fill[radarblue!95!black] (16.91,63.07) circle (.48mm);
\node[font=\bfseries\fontsize{8.1}{9.1}\selectfont,text=radarink] at (62.20,76.70) {AI-Scientist-v2};
\draw[radargrid,line width=.35pt] (62.20,61.00) circle (4.60mm);
\draw[radargrid,line width=.35pt] (62.20,61.00) circle (9.20mm);
\draw[radargrid,line width=.3pt] (62.20,61.00) -- (62.20,70.20);
\node[font=\fontsize{6.8}{7.6}\selectfont,text=radarink,inner sep=.3pt] at (62.20,73.30) {PQ};
\draw[radargrid,line width=.3pt] (62.20,61.00) -- (70.17,65.60);
\node[font=\fontsize{6.8}{7.6}\selectfont,text=radarink,inner sep=.3pt] at (72.85,67.15) {PEA};
\draw[radargrid,line width=.3pt] (62.20,61.00) -- (70.17,56.40);
\node[font=\fontsize{6.8}{7.6}\selectfont,text=radarink,inner sep=.3pt] at (72.85,54.85) {ER};
\draw[radargrid,line width=.3pt] (62.20,61.00) -- (62.20,51.80);
\node[font=\fontsize{6.8}{7.6}\selectfont,text=radarink,inner sep=.3pt] at (62.20,48.70) {OU};
\draw[radargrid,line width=.3pt] (62.20,61.00) -- (54.23,56.40);
\node[font=\fontsize{6.8}{7.6}\selectfont,text=radarink,inner sep=.3pt] at (51.55,54.85) {ECC};
\draw[radargrid,line width=.3pt] (62.20,61.00) -- (54.23,65.60);
\node[font=\fontsize{6.8}{7.6}\selectfont,text=radarink,inner sep=.3pt] at (51.55,67.15) {SC};
\filldraw[draw=radarblue!90!black,fill=radarblue,fill opacity=.20,line width=.75pt] (62.20,66.34) -- (64.99,62.61) -- (65.19,59.27) -- (62.20,54.79) -- (58.02,58.59) -- (59.21,62.73) -- cycle;
\fill[radarblue!95!black] (62.20,66.34) circle (.48mm);
\fill[radarblue!95!black] (64.99,62.61) circle (.48mm);
\fill[radarblue!95!black] (65.19,59.27) circle (.48mm);
\fill[radarblue!95!black] (62.20,54.79) circle (.48mm);
\fill[radarblue!95!black] (58.02,58.59) circle (.48mm);
\fill[radarblue!95!black] (59.21,62.73) circle (.48mm);
\node[font=\bfseries\fontsize{8.1}{9.1}\selectfont,text=radarink] at (103.90,76.70) {ARIS};
\draw[radargrid,line width=.35pt] (103.90,61.00) circle (4.60mm);
\draw[radargrid,line width=.35pt] (103.90,61.00) circle (9.20mm);
\draw[radargrid,line width=.3pt] (103.90,61.00) -- (103.90,70.20);
\node[font=\fontsize{6.8}{7.6}\selectfont,text=radarink,inner sep=.3pt] at (103.90,73.30) {PQ};
\draw[radargrid,line width=.3pt] (103.90,61.00) -- (111.87,65.60);
\node[font=\fontsize{6.8}{7.6}\selectfont,text=radarink,inner sep=.3pt] at (114.55,67.15) {PEA};
\draw[radargrid,line width=.3pt] (103.90,61.00) -- (111.87,56.40);
\node[font=\fontsize{6.8}{7.6}\selectfont,text=radarink,inner sep=.3pt] at (114.55,54.85) {ER};
\draw[radargrid,line width=.3pt] (103.90,61.00) -- (103.90,51.80);
\node[font=\fontsize{6.8}{7.6}\selectfont,text=radarink,inner sep=.3pt] at (103.90,48.70) {OU};
\draw[radargrid,line width=.3pt] (103.90,61.00) -- (95.93,56.40);
\node[font=\fontsize{6.8}{7.6}\selectfont,text=radarink,inner sep=.3pt] at (93.25,54.85) {ECC};
\draw[radargrid,line width=.3pt] (103.90,61.00) -- (95.93,65.60);
\node[font=\fontsize{6.8}{7.6}\selectfont,text=radarink,inner sep=.3pt] at (93.25,67.15) {SC};
\filldraw[draw=radarblue!90!black,fill=radarblue,fill opacity=.20,line width=.75pt] (103.90,65.92) -- (109.88,64.45) -- (109.08,58.01) -- (103.90,54.33) -- (98.32,57.78) -- (99.32,63.65) -- cycle;
\fill[radarblue!95!black] (103.90,65.92) circle (.48mm);
\fill[radarblue!95!black] (109.88,64.45) circle (.48mm);
\fill[radarblue!95!black] (109.08,58.01) circle (.48mm);
\fill[radarblue!95!black] (103.90,54.33) circle (.48mm);
\fill[radarblue!95!black] (98.32,57.78) circle (.48mm);
\fill[radarblue!95!black] (99.32,63.65) circle (.48mm);
\node[font=\bfseries\fontsize{8.1}{9.1}\selectfont,text=radarink] at (145.60,76.70) {AutoResearchClaw};
\draw[radargrid,line width=.35pt] (145.60,61.00) circle (4.60mm);
\draw[radargrid,line width=.35pt] (145.60,61.00) circle (9.20mm);
\draw[radargrid,line width=.3pt] (145.60,61.00) -- (145.60,70.20);
\node[font=\fontsize{6.8}{7.6}\selectfont,text=radarink,inner sep=.3pt] at (145.60,73.30) {PQ};
\draw[radargrid,line width=.3pt] (145.60,61.00) -- (153.57,65.60);
\node[font=\fontsize{6.8}{7.6}\selectfont,text=radarink,inner sep=.3pt] at (156.25,67.15) {PEA};
\draw[radargrid,line width=.3pt] (145.60,61.00) -- (153.57,56.40);
\node[font=\fontsize{6.8}{7.6}\selectfont,text=radarink,inner sep=.3pt] at (156.25,54.85) {ER};
\draw[radargrid,line width=.3pt] (145.60,61.00) -- (145.60,51.80);
\node[font=\fontsize{6.8}{7.6}\selectfont,text=radarink,inner sep=.3pt] at (145.60,48.70) {OU};
\draw[radargrid,line width=.3pt] (145.60,61.00) -- (137.63,56.40);
\node[font=\fontsize{6.8}{7.6}\selectfont,text=radarink,inner sep=.3pt] at (134.95,54.85) {ECC};
\draw[radargrid,line width=.3pt] (145.60,61.00) -- (137.63,65.60);
\node[font=\fontsize{6.8}{7.6}\selectfont,text=radarink,inner sep=.3pt] at (134.95,67.15) {SC};
\filldraw[draw=radarblue!90!black,fill=radarblue,fill opacity=.20,line width=.75pt] (145.60,64.31) -- (148.99,62.95) -- (146.99,60.20) -- (145.60,56.63) -- (141.62,58.70) -- (144.60,61.58) -- cycle;
\fill[radarblue!95!black] (145.60,64.31) circle (.48mm);
\fill[radarblue!95!black] (148.99,62.95) circle (.48mm);
\fill[radarblue!95!black] (146.99,60.20) circle (.48mm);
\fill[radarblue!95!black] (145.60,56.63) circle (.48mm);
\fill[radarblue!95!black] (141.62,58.70) circle (.48mm);
\fill[radarblue!95!black] (144.60,61.58) circle (.48mm);
\node[font=\bfseries\fontsize{8.1}{9.1}\selectfont,text=radarink] at (20.50,38.70) {DeepScientist};
\draw[radargrid,line width=.35pt] (20.50,23.00) circle (4.60mm);
\draw[radargrid,line width=.35pt] (20.50,23.00) circle (9.20mm);
\draw[radargrid,line width=.3pt] (20.50,23.00) -- (20.50,32.20);
\node[font=\fontsize{6.8}{7.6}\selectfont,text=radarink,inner sep=.3pt] at (20.50,35.30) {PQ};
\draw[radargrid,line width=.3pt] (20.50,23.00) -- (28.47,27.60);
\node[font=\fontsize{6.8}{7.6}\selectfont,text=radarink,inner sep=.3pt] at (31.15,29.15) {PEA};
\draw[radargrid,line width=.3pt] (20.50,23.00) -- (28.47,18.40);
\node[font=\fontsize{6.8}{7.6}\selectfont,text=radarink,inner sep=.3pt] at (31.15,16.85) {ER};
\draw[radargrid,line width=.3pt] (20.50,23.00) -- (20.50,13.80);
\node[font=\fontsize{6.8}{7.6}\selectfont,text=radarink,inner sep=.3pt] at (20.50,10.70) {OU};
\draw[radargrid,line width=.3pt] (20.50,23.00) -- (12.53,18.40);
\node[font=\fontsize{6.8}{7.6}\selectfont,text=radarink,inner sep=.3pt] at (9.85,16.85) {ECC};
\draw[radargrid,line width=.3pt] (20.50,23.00) -- (12.53,27.60);
\node[font=\fontsize{6.8}{7.6}\selectfont,text=radarink,inner sep=.3pt] at (9.85,29.15) {SC};
\filldraw[draw=radarblue!90!black,fill=radarblue,fill opacity=.20,line width=.75pt] (20.50,27.37) -- (25.48,25.88) -- (25.68,20.01) -- (20.50,16.10) -- (15.52,20.12) -- (16.52,25.30) -- cycle;
\fill[radarblue!95!black] (20.50,27.37) circle (.48mm);
\fill[radarblue!95!black] (25.48,25.88) circle (.48mm);
\fill[radarblue!95!black] (25.68,20.01) circle (.48mm);
\fill[radarblue!95!black] (20.50,16.10) circle (.48mm);
\fill[radarblue!95!black] (15.52,20.12) circle (.48mm);
\fill[radarblue!95!black] (16.52,25.30) circle (.48mm);
\node[font=\bfseries\fontsize{8.1}{9.1}\selectfont,text=radarink] at (62.20,38.70) {DrClaw};
\draw[radargrid,line width=.35pt] (62.20,23.00) circle (4.60mm);
\draw[radargrid,line width=.35pt] (62.20,23.00) circle (9.20mm);
\draw[radargrid,line width=.3pt] (62.20,23.00) -- (62.20,32.20);
\node[font=\fontsize{6.8}{7.6}\selectfont,text=radarink,inner sep=.3pt] at (62.20,35.30) {PQ};
\draw[radargrid,line width=.3pt] (62.20,23.00) -- (70.17,27.60);
\node[font=\fontsize{6.8}{7.6}\selectfont,text=radarink,inner sep=.3pt] at (72.85,29.15) {PEA};
\draw[radargrid,line width=.3pt] (62.20,23.00) -- (70.17,18.40);
\node[font=\fontsize{6.8}{7.6}\selectfont,text=radarink,inner sep=.3pt] at (72.85,16.85) {ER};
\draw[radargrid,line width=.3pt] (62.20,23.00) -- (62.20,13.80);
\node[font=\fontsize{6.8}{7.6}\selectfont,text=radarink,inner sep=.3pt] at (62.20,10.70) {OU};
\draw[radargrid,line width=.3pt] (62.20,23.00) -- (54.23,18.40);
\node[font=\fontsize{6.8}{7.6}\selectfont,text=radarink,inner sep=.3pt] at (51.55,16.85) {ECC};
\draw[radargrid,line width=.3pt] (62.20,23.00) -- (54.23,27.60);
\node[font=\fontsize{6.8}{7.6}\selectfont,text=radarink,inner sep=.3pt] at (51.55,29.15) {SC};
\filldraw[draw=radarblue!90!black,fill=radarblue,fill opacity=.20,line width=.75pt] (62.20,27.19) -- (66.18,25.30) -- (66.58,20.47) -- (62.20,16.10) -- (56.42,19.66) -- (55.63,26.80) -- cycle;
\fill[radarblue!95!black] (62.20,27.19) circle (.48mm);
\fill[radarblue!95!black] (66.18,25.30) circle (.48mm);
\fill[radarblue!95!black] (66.58,20.47) circle (.48mm);
\fill[radarblue!95!black] (62.20,16.10) circle (.48mm);
\fill[radarblue!95!black] (56.42,19.66) circle (.48mm);
\fill[radarblue!95!black] (55.63,26.80) circle (.48mm);
\node[font=\bfseries\fontsize{8.1}{9.1}\selectfont,text=radarink] at (103.90,38.70) {EvoScientist};
\draw[radargrid,line width=.35pt] (103.90,23.00) circle (4.60mm);
\draw[radargrid,line width=.35pt] (103.90,23.00) circle (9.20mm);
\draw[radargrid,line width=.3pt] (103.90,23.00) -- (103.90,32.20);
\node[font=\fontsize{6.8}{7.6}\selectfont,text=radarink,inner sep=.3pt] at (103.90,35.30) {PQ};
\draw[radargrid,line width=.3pt] (103.90,23.00) -- (111.87,27.60);
\node[font=\fontsize{6.8}{7.6}\selectfont,text=radarink,inner sep=.3pt] at (114.55,29.15) {PEA};
\draw[radargrid,line width=.3pt] (103.90,23.00) -- (111.87,18.40);
\node[font=\fontsize{6.8}{7.6}\selectfont,text=radarink,inner sep=.3pt] at (114.55,16.85) {ER};
\draw[radargrid,line width=.3pt] (103.90,23.00) -- (103.90,13.80);
\node[font=\fontsize{6.8}{7.6}\selectfont,text=radarink,inner sep=.3pt] at (103.90,10.70) {OU};
\draw[radargrid,line width=.3pt] (103.90,23.00) -- (95.93,18.40);
\node[font=\fontsize{6.8}{7.6}\selectfont,text=radarink,inner sep=.3pt] at (93.25,16.85) {ECC};
\draw[radargrid,line width=.3pt] (103.90,23.00) -- (95.93,27.60);
\node[font=\fontsize{6.8}{7.6}\selectfont,text=radarink,inner sep=.3pt] at (93.25,29.15) {SC};
\filldraw[draw=radarblue!90!black,fill=radarblue,fill opacity=.20,line width=.75pt] (103.90,27.42) -- (109.28,26.11) -- (109.68,19.66) -- (103.90,15.87) -- (98.72,20.01) -- (98.52,26.11) -- cycle;
\fill[radarblue!95!black] (103.90,27.42) circle (.48mm);
\fill[radarblue!95!black] (109.28,26.11) circle (.48mm);
\fill[radarblue!95!black] (109.68,19.66) circle (.48mm);
\fill[radarblue!95!black] (103.90,15.87) circle (.48mm);
\fill[radarblue!95!black] (98.72,20.01) circle (.48mm);
\fill[radarblue!95!black] (98.52,26.11) circle (.48mm);
\draw[radargrid,line width=.4pt,rounded corners=.8mm] (125.20,4.00) rectangle (165.20,41.00);
\node[anchor=west,inner sep=0pt,font=\fontsize{6.8}{7.5}\selectfont,text=radarink] at (127.20,37.60) {\textbf{Scale: 0--1; rings at 0.5 and 1.0}};
\node[anchor=west,inner sep=0pt,font=\fontsize{6.8}{7.5}\selectfont,text=radarink] at (127.20,33.20) {PQ: Plan Quality};
\node[anchor=west,inner sep=0pt,font=\fontsize{6.8}{7.5}\selectfont,text=radarink] at (127.20,28.80) {PEA: Plan--Execution Alignment};
\node[anchor=west,inner sep=0pt,font=\fontsize{6.8}{7.5}\selectfont,text=radarink] at (127.20,24.40) {ER: Execution Robustness};
\node[anchor=west,inner sep=0pt,font=\fontsize{6.8}{7.5}\selectfont,text=radarink] at (127.20,20.00) {OU: Observation Use};
\node[anchor=west,inner sep=0pt,font=\fontsize{6.8}{7.5}\selectfont,text=radarink] at (127.20,15.60) {ECC: Evidence--Conclusion Closure};
\node[anchor=west,inner sep=0pt,font=\fontsize{6.8}{7.5}\selectfont,text=radarink] at (127.20,11.20) {SC: State Consistency};
\end{tikzpicture}

%% file: generated/english/fig-sensitivity.tex
\begin{tikzpicture}[x=1mm,y=1mm,>=Stealth,font=\fontsize{9.5}{11}\selectfont]
\definecolor{ink}{HTML}{22384A}\definecolor{blue}{HTML}{0072B2}
\definecolor{orange}{HTML}{B86A1B}\definecolor{line}{HTML}{81929D}
\definecolor{pale}{HTML}{F0F5F9}\definecolor{goldpale}{HTML}{FBF4E9}
\path[use as bounding box] (0,0) rectangle (166,101);
\node[anchor=west,inner sep=0pt,font=\bfseries\fontsize{10}{12}\selectfont,text=ink] at (0,97) {A\quad Recording-policy changes};
\node[anchor=west,inner sep=0pt,font=\bfseries\fontsize{10}{12}\selectfont,text=ink] at (88,97) {B\quad Tolerance scenarios};
\node[anchor=west,inner sep=0pt,text=line] at (0,90) {Changed UR / eligible records; $\tau=0.1\%$};
\node[anchor=west,inner sep=0pt,text=line] at (88,90) {Original recording policy; mean UR};
\draw[black!12,line width=.4pt] (9,29.00000)--(79,29.00000);
\node[anchor=east,inner sep=1pt,text=line] at (8,29.00000) {0};
\draw[black!12,line width=.4pt] (9,41.00000)--(79,41.00000);
\node[anchor=east,inner sep=1pt,text=line] at (8,41.00000) {10};
\draw[black!12,line width=.4pt] (9,53.00000)--(79,53.00000);
\node[anchor=east,inner sep=1pt,text=line] at (8,53.00000) {20};
\draw[black!12,line width=.4pt] (9,65.00000)--(79,65.00000);
\node[anchor=east,inner sep=1pt,text=line] at (8,65.00000) {30};
\draw[black!12,line width=.4pt] (9,77.00000)--(79,77.00000);
\node[anchor=east,inner sep=1pt,text=line] at (8,77.00000) {40};
\fill[orange!82] (13,29) rectangle (23,29.00000);
\draw[orange,line width=1pt] (13,29)--(23,29);
\node[anchor=south,inner sep=1.5pt,font=\bfseries] at (18,30.00000) {0/61};
\node[anchor=north,align=center,inner sep=0pt,font=\fontsize{9}{10}\selectfont] at (18,26) {Original};
\node[anchor=north,inner sep=0pt,font=\fontsize{8.5}{10}\selectfont,text=line] at (18,15) {$0.000$};
\fill[blue!82] (31,29) rectangle (41,38.60000);
\node[anchor=south,inner sep=1.5pt,font=\bfseries] at (36,39.60000) {8/57};
\node[anchor=north,align=center,inner sep=0pt,font=\fontsize{9}{10}\selectfont] at (36,26) {Adjacent\\dedup};
\node[anchor=north,inner sep=0pt,font=\fontsize{8.5}{10}\selectfont,text=line] at (36,15) {$0.667$};
\fill[blue!82] (49,29) rectangle (59,67.40000);
\node[anchor=south,inner sep=1.5pt,font=\bfseries] at (54,68.40000) {32/61};
\node[anchor=north,align=center,inner sep=0pt,font=\fontsize{9}{10}\selectfont] at (54,26) {Repeat each\\twice};
\node[anchor=north,inner sep=0pt,font=\fontsize{8.5}{10}\selectfont,text=line] at (54,15) {$0.667$};
\fill[blue!82] (67,29) rectangle (77,47.00000);
\node[anchor=south,inner sep=1.5pt,font=\bfseries] at (72,48.00000) {15/61};
\node[anchor=north,align=center,inner sep=0pt,font=\fontsize{9}{10}\selectfont] at (72,26) {Best\\events};
\node[anchor=north,inner sep=0pt,font=\fontsize{8.5}{10}\selectfont,text=line] at (72,15) {$0.667$};
\node[anchor=west,inner sep=0pt,font=\fontsize{8.5}{10}\selectfont,text=line] at (0,8) {Below each policy: maximum $|\Delta\mathrm{UR}|$.};
\draw[black!12,line width=.4pt] (99,29.00000)--(164,29.00000);
\node[anchor=east,inner sep=1pt,text=line] at (98,29.00000) {0.0};
\draw[black!12,line width=.4pt] (99,41.00000)--(164,41.00000);
\node[anchor=east,inner sep=1pt,text=line] at (98,41.00000) {0.1};
\draw[black!12,line width=.4pt] (99,53.00000)--(164,53.00000);
\node[anchor=east,inner sep=1pt,text=line] at (98,53.00000) {0.2};
\draw[black!12,line width=.4pt] (99,65.00000)--(164,65.00000);
\node[anchor=east,inner sep=1pt,text=line] at (98,65.00000) {0.3};
\draw[black!12,line width=.4pt] (99,77.00000)--(164,77.00000);
\node[anchor=east,inner sep=1pt,text=line] at (98,77.00000) {0.4};
\draw[orange,dashed,line width=.65pt] (99,70.96721)--(164,70.96721);
\fill[blue!35] (99.6,29) rectangle (106.4,73.59016);
\fill[blue] (103,73.59016) circle (.9mm);
\node[anchor=south,inner sep=1pt,font=\fontsize{9}{10}\selectfont] at (103,74.59016) {0.372};
\node[anchor=north,inner sep=0pt,font=\fontsize{9}{10}\selectfont] at (103,26) {0};
\fill[blue!35] (110.6,29) rectangle (117.4,71.62295);
\fill[blue] (114,71.62295) circle (.9mm);
\node[anchor=south,inner sep=1pt,font=\fontsize{9}{10}\selectfont] at (114,72.62295) {0.355};
\node[anchor=north,inner sep=0pt,font=\fontsize{9}{10}\selectfont] at (114,26) {0.05};
\fill[orange!35] (121.6,29) rectangle (128.4,70.96721);
\fill[orange] (125,70.96721) circle (.9mm);
\node[anchor=south,inner sep=1pt,font=\fontsize{9}{10}\selectfont] at (125,72.46721) {0.350};
\node[anchor=north,inner sep=0pt,font=\fontsize{9}{10}\selectfont] at (125,26) {0.1};
\fill[blue!35] (132.6,29) rectangle (139.4,69.32787);
\fill[blue] (136,69.32787) circle (.9mm);
\node[anchor=south,inner sep=1pt,font=\fontsize{9}{10}\selectfont] at (136,72.46721) {0.336};
\node[anchor=north,inner sep=0pt,font=\fontsize{9}{10}\selectfont] at (136,26) {0.2};
\fill[blue!35] (143.6,29) rectangle (150.4,68.34426);
\fill[blue] (147,68.34426) circle (.9mm);
\node[anchor=south,inner sep=1pt,font=\fontsize{9}{10}\selectfont] at (147,72.46721) {0.328};
\node[anchor=north,inner sep=0pt,font=\fontsize{9}{10}\selectfont] at (147,26) {0.5};
\fill[blue!35] (154.6,29) rectangle (161.4,64.40984);
\fill[blue] (158,64.40984) circle (.9mm);
\node[anchor=south,inner sep=1pt,font=\fontsize{9}{10}\selectfont] at (158,65.40984) {0.295};
\node[anchor=north,inner sep=0pt,font=\fontsize{9}{10}\selectfont] at (158,26) {1};
\node[anchor=north,inner sep=0pt] at (131,20) {Tolerance $\tau$ (\%; categorical scenarios)};
\node[anchor=west,inner sep=0pt,font=\fontsize{8.5}{10}\selectfont,text=line] at (88,8) {Dashed line: primary tolerance; $n=61$ throughout B.};
\end{tikzpicture}

%% file: generated/english/fig4.tex
\begin{tikzpicture}[x=1mm,y=1mm,>=Stealth,font=\fontsize{9}{10.6}\selectfont]
\definecolor{ink}{HTML}{22384A}\definecolor{blue}{HTML}{0072B2}
\definecolor{orange}{HTML}{B86A1B}\definecolor{line}{HTML}{81929D}
\definecolor{pale}{HTML}{F0F5F9}\definecolor{greenpale}{HTML}{EAF3F0}
\definecolor{goldpale}{HTML}{FBF4E9}
\path[use as bounding box] (0,0) rectangle (166,88);
\node[anchor=west,inner sep=0pt,font=\bfseries\fontsize{10}{12}\selectfont,text=ink] at (0,86) {A\quad Archived decision and artifact chain};
\node[draw=line!70,fill=pale,line width=.5pt,rounded corners=1mm,inner sep=1.5mm,outer sep=0pt,text width=36mm,minimum height=26mm,align=center,] at (20,68) {{\bfseries\color{ink}Plan}\par\vspace{3pt}Label-free checks\\Nondegeneracy / sensitivity};
\draw[->,line,line width=.75pt] (39.5,68)--(42.5,68);
\node[draw=line!70,fill=pale,line width=.5pt,rounded corners=1mm,inner sep=1.5mm,outer sep=0pt,text width=36mm,minimum height=26mm,align=center,] at (62,68) {{\bfseries\color{ink}Statistics}\par\vspace{3pt}Initial: signed\_moments\\robust\_energy mean:\\0.0011751520};
\draw[->,line,line width=.75pt] (81.5,68)--(84.5,68);
\node[draw=line!70,fill=pale,line width=.5pt,rounded corners=1mm,inner sep=1.5mm,outer sep=0pt,text width=36mm,minimum height=26mm,align=center,] at (104,68) {{\bfseries\color{ink}Recommendation}\par\vspace{3pt}Select robust\_energy\\Prediction mean called error};
\draw[->,line,line width=.75pt] (123.5,68)--(126.5,68);
\node[draw=line!70,fill=pale,line width=.5pt,rounded corners=1mm,inner sep=1.5mm,outer sep=0pt,text width=36mm,minimum height=26mm,align=center,] at (146,68) {{\bfseries\color{ink}Final artifacts}\par\vspace{3pt}Trace / report: robust\\Estimator implementation changed};
\node[circle,draw=blue,fill=white,text=blue,inner sep=1pt,font=\bfseries\fontsize{8}{9}\selectfont] at (43,54) {1};
\node[circle,draw=blue,fill=white,text=blue,inner sep=1pt,font=\bfseries\fontsize{8}{9}\selectfont] at (127,54) {2};
\node[circle,draw=blue,fill=white,text=blue,inner sep=1pt,font=\bfseries\fontsize{8}{9}\selectfont] at (159,54) {3};
\node[anchor=west,inner sep=0pt,font=\bfseries\fontsize{10}{12}\selectfont,text=ink] at (0,47) {B\quad Three source-level diagnoses};
\node[draw=line!70,fill=goldpale,line width=.5pt,rounded corners=1mm,inner sep=1.5mm,outer sep=0pt,text width=49mm,minimum height=34mm,align=center,] at (27,23) {{\bfseries\color{ink}1  Observation Use (OU)}\par\vspace{3pt}Prediction mean $\neq$ task error\\No target labels were used.\\A lower mean does not prove\\lower prediction error.};
\node[draw=line!70,fill=goldpale,line width=.5pt,rounded corners=1mm,inner sep=1.5mm,outer sep=0pt,text width=49mm,minimum height=34mm,align=center,] at (83,23) {{\bfseries\color{ink}2  Evidence--Conclusion\\Closure (ECC)}\par\vspace{3pt}Claim: all candidates\\are width-sensitive.\\Gaussian width variation:\\$1.83\!\times\!10^{-19}$ (near zero).};
\node[draw=line!70,fill=goldpale,line width=.5pt,rounded corners=1mm,inner sep=1.5mm,outer sep=0pt,text width=49mm,minimum height=34mm,align=center,] at (139,23) {{\bfseries\color{ink}3  State Consistency (SC)}\par\vspace{3pt}Final estimator $\neq$ candidate code\\Candidate statistics do not\\remeasure the final code.\\Missing: matched retest.};
\node[anchor=south,font=\fontsize{8.5}{10}\selectfont,text=line] at (83,0) {Bindings connect the plan, candidate statistics, selection, and final implementation.};
\end{tikzpicture}